\documentclass[10pt,letterpaper]{article}
\usepackage[T1]{fontenc}
\usepackage{lmodern}
\usepackage[scale=0.94]{tgheros}
\usepackage[letterpaper,hmargin=25mm,top=22.5mm,bottom=25mm,footskip=10mm]{geometry}
\usepackage{microtype,amsmath,amssymb,graphicx,booktabs}
\usepackage[dvipsnames]{xcolor}
\usepackage{tcolorbox,titlesec,enumitem}
\usepackage[authoryear,round]{natbib}
\usepackage[hyphens]{url}
\usepackage{caption}
\usepackage{xspace}
\usepackage{multirow}
\usepackage{makecell}
\usepackage[normalem]{ulem}
\newcommand{\paper}{JEPA-SIM\xspace}
\newcommand{\sg}{\operatorname{sg}}

\definecolor{reportpanel}{HTML}{F1F4F7}
\definecolor{reportink}{HTML}{1C2B33}
\definecolor{reportblue}{HTML}{0064E0}
\usepackage[breaklinks,colorlinks,allcolors=reportblue]{hyperref}
\usepackage[capitalise,nameinlink,noabbrev]{cleveref}
\hypersetup{
  pdftitle={JEPA-SIM: Render-Free Closed-Loop Driving Simulation},
  pdfauthor={Linqi Yang, Shengyi Chen, Mantang Guo, Xiaozhi Chen}}
\AtBeginDocument{\let\cite\citep}
\setlist{leftmargin=2em, topsep=0pt, itemsep=4pt, parsep=0pt}
\titleformat{\section}{\sffamily\bfseries\fontsize{13.5}{16}\selectfont}{\thesection}{1em}{}
\titleformat{\subsection}{\sffamily\bfseries\fontsize{11.25}{14}\selectfont}{\thesubsection}{1em}{}
\titleformat{\subsubsection}{\sffamily\bfseries}{\thesubsubsection}{1em}{}
\titleformat{\paragraph}[runin]{\normalfont\bfseries}{}{0pt}{}
\titlespacing*{\section}{0pt}{16pt plus 2pt minus 2pt}{4pt}
\titlespacing*{\subsection}{0pt}{9pt plus 2pt minus 2pt}{1pt}
\titlespacing*{\subsubsection}{0pt}{6pt}{0pt}
\titlespacing*{\paragraph}{0pt}{2pt}{.65em}
\title{JEPA-SIM: Render-Free Closed-Loop\\Driving Simulation}
\author{Linqi Yang\textsuperscript{1},\enspace
  Shengyi Chen\textsuperscript{1,$\dagger$},\enspace
  Mantang Guo\textsuperscript{1},\enspace
  Xiaozhi Chen\textsuperscript{1}}
\newcommand{\reportemail}[1]{\href{mailto:#1@zyt.com}{\texttt{#1@zyt.com}}}
\newcommand{\reportlabel}[1]{{\sffamily\bfseries #1}}
\renewenvironment{abstract}{\par\color{reportink}\ignorespaces}{\par}
\makeatletter
\renewcommand{\maketitle}{%
  \begin{tcolorbox}[colback=reportpanel,colframe=reportpanel,boxrule=0pt,
    arc=10pt,boxsep=0pt,left=17pt,right=17pt,top=16pt,bottom=16pt,
    before skip=0pt,after skip=0pt]
    \setlength{\parindent}{0pt}\setlength{\parskip}{0pt}%
    {\raggedright\sffamily\bfseries\fontsize{19.4}{20.5}\selectfont\@title\par}
    \vspace{8pt}
    {\sffamily\bfseries\fontsize{10}{12}\selectfont\@author\par}
    \vspace{4pt}
    \textsuperscript{1}Zhuoyu Technology\quad
    {\small\textsuperscript{$\dagger$}Project lead.}\par
    \vspace{14pt}
    \begin{abstract}
Closed-loop driving simulation requires observations that respond to a driving policy’s executed actions.
Rendering camera images and re-encoding them incurs repeated computation and can introduce reconstruction artifacts into the policy’s inputs.
We present \textbf{\paper}, a render-free simulator that predicts multi-camera features directly while keeping the downstream driving model frozen.
Following the principle of joint-embedding predictive architectures (JEPA), the predictor learns from real-image features produced by the same frozen encoder, conditioned on feature history, executed ego motion, and camera-space agent and map layouts.
We train the predictor on its own predicted histories to expose it to accumulated errors during closed-loop rollout.
On nuScenes and OpenScene, \paper improves open-loop planning consistency over rendering-based simulators, with $10$--$18\times$ faster observation generation on nuScenes and $8$--$26\times$ on \mbox{OpenScene}.
In closed-loop autoregressive rollouts against the driving model's real-vehicle trajectories, it achieves the lowest error on six of seven consistency metrics and an $8\times$ observation-generation speedup.
\end{abstract}

    \vspace{14pt}
    {\small
      \begin{tabular}[b]{@{}l@{\enspace}l@{}}
        \reportlabel{Contact:} & \reportemail{ace.yang},\enspace \reportemail{shengyi.chen},\\
          & \reportemail{mantang.guo},\enspace \reportemail{xiaozhi.chen}\\
        \reportlabel{Code:} & \href{https://github.com/ZYT-AIM/jepa-sim}{\texttt{github.com/ZYT-AIM/jepa-sim}}%
          \quad\reportlabel{Project Page:}\enspace
          \href{https://zyt-aim.github.io/jepa-sim/}{\texttt{zyt-aim.github.io/jepa-sim/}}
      \end{tabular}}\hfill
    \includegraphics[width=34pt]{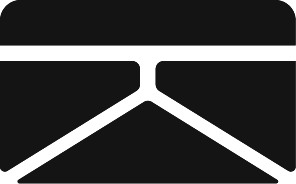}%
  \end{tcolorbox}%
}
\makeatother

\begin{document}
\maketitle
\suppressfloats[t]
\begin{figure}[t]
\centering
\includegraphics[width=\linewidth]{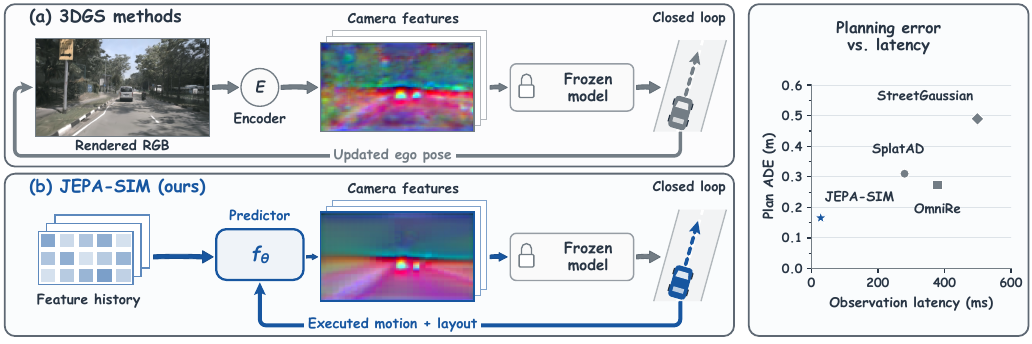}
\caption{\textbf{\paper: render-free observation prediction for closed-loop driving simulation.}
(a) 3DGS methods render RGB views at the updated ego pose and encode them with $E$.
(b) \paper predicts camera features directly from feature history, executed ego motion, and camera-space layouts, preserving the frozen model's downstream computation.
Right: nuScenes Plan ADE at observation offset $\Delta t=0.5$\,s versus observation latency for SplatAD, OmniRe, StreetGaussian, and \paper (\cref{tab:public-main}).
Latency includes observation generation and image encoding but excludes planning and control; lower is better on both axes.}
\label{fig:teaser}
\end{figure}

\section{Introduction}
\label{sec:intro}

Closed-loop driving simulation requires observations that respond to a policy's executed actions.
When a vehicle brakes, changes lanes, or steers around an obstacle, the next observation must reflect the resulting ego pose and surrounding traffic.
Neural reconstruction supports this feedback loop by reconstructing scenes from recorded data and rendering camera views at simulated poses~\cite{unisim,neurad}.

Dynamic extensions of 3D Gaussian Splatting~\cite{3dgs}, including Street Gaussians~\cite{streetgs} and SplatAD~\cite{splatad}, make this approach practical through fast rendering.
Yet generating each observation still requires rendering and encoding every camera view before the next decision.
As the ego departs from the recorded path, limited camera coverage can expose reconstruction artifacts that alter the features received by the driving model.
These costs and input distortions recur as observations drive actions and actions determine subsequent viewpoints.

The driving model's visual features provide a direct target for simulation.
We introduce \textbf{\paper}, a render-free closed-loop simulator that applies the principle of Joint-Embedding Predictive Architectures (JEPA)~\cite{ijepa} at this interface (\cref{fig:teaser}).
A frozen encoder maps real images to context and target features; a learned predictor generates the next observation from feature history, executed ego motion, and camera-space agent and map layouts.
Motion specifies the viewpoint change, while layouts locate scene elements at the updated pose.
Because predicted observations become future context, teacher-forced training is followed by rollout training on the predictor's own histories.

The prediction interface determines which driving computations remain active.
FlowSim~\cite{flowsim}, the closest latent driving simulator, predicts post-fusion representations such as UniAD bird's-eye-view features.
On nuScenes and in-house, \paper predicts camera features upstream of fusion, so the frozen driving model updates its own memory and produces plans from each observation.
We evaluate nuScenes/UniAD~\cite{nuscenes,uniad} and an OpenScene/Latent TransFuser~\cite{transfuser} adaptation through NAVSIM~\cite{navsim}.
Unlike representation models used to search action sequences~\cite{dinowm,vjepa2}, our predictor supplies observations to an existing perception-and-planning model.

Our contributions are:
\begin{itemize}
    \item We introduce \paper, which simulates observations directly at a frozen driving model's multi-camera feature interface. This removes recurrent RGB rendering and image encoding while preserving the model's native fusion, temporal memory, perception, and planning.
    \item We develop a predictor conditioned on executed ego motion and camera-space layouts, with rollout training on its own feature histories. This couples predicted observations with policy execution in a closed loop without future real-image refresh.
    \item We demonstrate better planning consistency than the compared rendering-based simulators on nuScenes and OpenScene, and the lowest error on six of seven in-house closed-loop metrics. Observation generation is $10$--$18\times$ faster on nuScenes, $8$--$26\times$ on OpenScene, and $8\times$ on the in-house benchmark.
\end{itemize}

\section{Related Work}
\label{sec:related}

\paragraph{Representation prediction and latent simulation.}
I-JEPA predicts target embeddings from image context~\cite{ijepa}; V-JEPA~2 and DINO-WM learn action-conditioned visual dynamics for planning~\cite{vjepa2,dinowm}.
Latent world models similarly learn compact dynamics for control and driving~\cite{planet,dreamerv3,law,occworld}.
FlowSim~\cite{flowsim} applies latent transitions to driving simulation, predicting internal representations from prior latents and target scene conditions.
For UniAD, it predicts post-fusion BEV features, whereas \paper predicts camera features before spatial and temporal fusion.
This preserves the driving model's native fusion and memory updates throughout the rollout.

\paragraph{Neural rendering for driving simulation.}
UniSim~\cite{unisim} and NeuRAD~\cite{neurad} reconstruct road scenes for sensor simulation; Street Gaussians~\cite{streetgs}, OmniRe~\cite{omnire}, and SplatAD~\cite{splatad} use dynamic Gaussian representations.
These approaches generate action-dependent camera views and support closed-loop evaluation~\cite{hugsim,neuroncap}.
\paper replaces recurrent rendering and image encoding with a transition learned directly from real-image features.

\paragraph{Generative driving world models.}
GAIA-1~\cite{gaia1}, Vista~\cite{vista}, Drive-WM~\cite{drivewm}, MagicDrive~\cite{magicdrive}, and DreamForge~\cite{dreamforge} synthesize driving images or videos under scene and motion conditions.
\paper shares these controls but predicts the feature tensors consumed by a frozen driving model, placing supervision at its observation interface.

\section{\paper}
\label{sec:method}
\begin{figure*}[t]
\centering
\includegraphics[width=\linewidth]{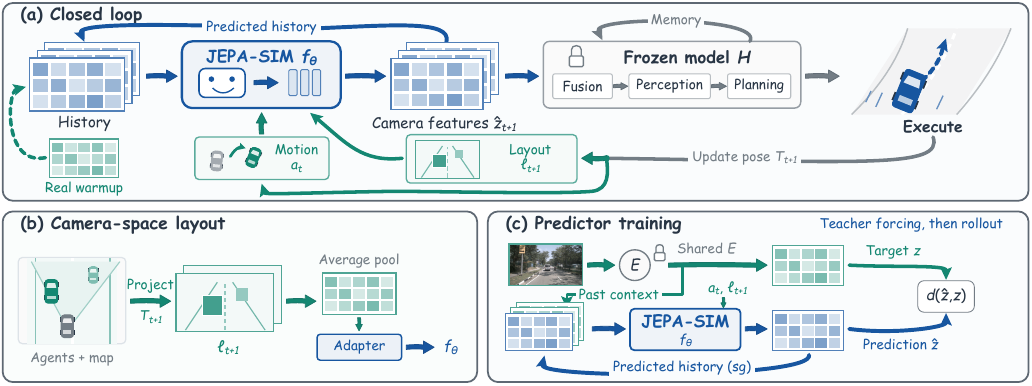}
\caption{\textbf{\paper couples feature prediction with policy execution.}
(a) After real-image initialization, predicted camera features drive frozen model $H$ and update the predictor's history.
Executed motion $a_t$ updates ego pose $T_{t+1}$, which determines the next camera-space layout $\ell_{t+1}$.
(b) Agent boxes and map polylines are projected at $T_{t+1}$, pooled to feature resolution, and embedded by a learned adapter.
(c) A shared frozen encoder $E$ supplies real-image context and targets; distance $d$ supervises predictions $\hat z$.
Teacher-forced training is followed by rollout training on predicted histories, with stop-gradient (sg) between prediction calls.
Blue denotes predictions, green data and conditions, and gray frozen modules; grids and paths are schematic.}
\label{fig:overview}
\end{figure*}

\paper predicts visual observations in the feature space of a frozen driving model (\cref{fig:overview}).
Executed motion and target-time layouts condition each prediction, which drives the policy and enters subsequent history.

\subsection{Predicting the observation interface}
\label{sec:interface}

Let $o_t=\{o_t^c\}_{c=1}^{C}$ denote $C$ camera images and $z_t=E(o_t)$ their spatial feature grids from frozen encoder $E$.
Downstream modules operate as
\begin{equation}
(\tau_t,m_{t+1})=H(z_t,m_t,q_t),
\label{eq:head}
\end{equation}
where $q_t$ is ego status, $m_t$ temporal memory, and $\tau_t$ the planned trajectory.
$H$ contains the frozen modules after the chosen interface.
Rendering-based simulation computes
\begin{equation}
 z_{t+1}^{\mathrm{RGB}}=E\!\left(R(\mathcal{S}_{t+1},T_{t+1})\right),
\label{eq:rgb}
\end{equation}
where $R$ renders scene state $\mathcal{S}_{t+1}$ at ego pose $T_{t+1}$.
\paper directly predicts the next feature observation:
\begin{equation}
\hat z_{t+1}=f_\theta(\hat z_{t-K+1:t},a_t,\ell_{t+1}),
\label{eq:predictor}
\end{equation}
using $K$ context frames, executed motion $a_t$, and target-time layout $\ell_{t+1}$.
On nuScenes, ego status $q_t$ enters only $H$.
Only $f_\theta$ and its conditioning modules are trained; $E$ and $H$ remain frozen.
Real-image targets $z_{t+1}=E(o_{t+1})$ define the required feature shapes and semantics.

\subsection{Executed motion and scene layout}
\label{sec:layout}

Executed motion uses relative ego pose $T_t^{-1}T_{t+1}$, represented on nuScenes by planar translation and heading change $(\Delta x,\Delta y,\Delta\psi)$.
Calibrated projection places filled agent boxes and lane/curb polylines in each camera view at the updated ego pose.
Average pooling aligns layouts with feature grids; a convolutional adapter and zero-initialized projection add geometry without perturbing the initial action-conditioned predictor.

Filled boxes retain interiors after pooling, whereas thin wireframes can leave interior tokens unconditioned.
The transformer combines layout, motion, and history in the frozen model's feature format.
Here, \emph{render-free} excludes RGB scene rendering but retains geometric layout projection.

\subsection{Training for recurrent prediction}
\label{sec:training}
\begin{figure}[t]
\centering
\includegraphics[width=.56\linewidth]{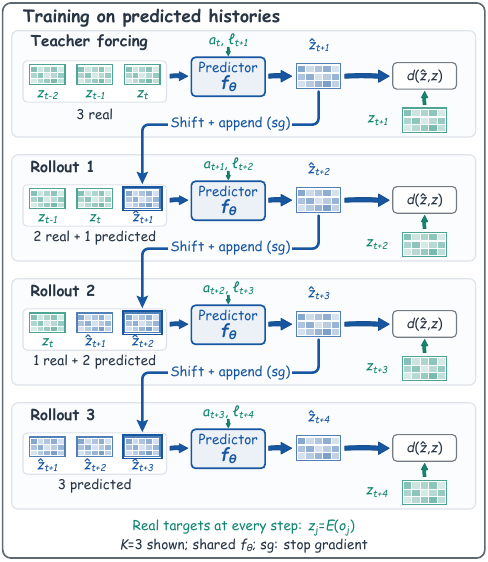}
\caption{\textbf{Rollout training uses predicted histories and real-image targets.}
The illustrated $K=3$ window drops its oldest frame and appends each prediction through stop-gradient (sg).
All steps share $f_\theta$; their targets $z_j=E(o_j)$ use frozen $E$.
Green: real features and conditions; blue: predictions and recurrence.
Teacher forcing shows the final causal prefix.}
\label{fig:training-detail}
\end{figure}

On nuScenes, fixed per-channel statistics standardize FPN levels as $\mathcal N_r(z)=(z-\mu_r)/\sigma_r$.
Prediction and recurrent history use standardized features, with $f_\theta$ in \cref{eq:predictor} converting between standardized and native scales.
Real-image supervision uses
\begin{equation}
 d(\hat z,z)=\frac{1}{4}\sum_{r=3}^{6}
\operatorname{mean}\!\left|
\mathcal N_r(\hat z^{(r)})-\mathcal N_r(z^{(r)})
\right|,
\label{eq:feature-loss}
\end{equation}
where the mean covers batch, cameras, channels, and native spatial positions at each level.

Teacher-forced (TF) training predicts next frames in one causal pass over real context $z_{t-K+1:t}$.
For predictions $\hat z_{j+1}^{\mathrm{TF}}$ from each prefix $z_{t-K+1:j}$ and its conditions, we optimize
\begin{equation}
\mathcal L_{\mathrm{TF}}=\frac{1}{K}\sum_{j=t-K+1}^{t}
 d(\hat z_{j+1}^{\mathrm{TF}},z_{j+1}).
\label{eq:tf}
\end{equation}
During simulation, generated features progressively replace real context (\cref{fig:training-detail}).
Rollout training appends $\hat z_{t+1}=\hat z_{t+1}^{\mathrm{TF}}$ to a sliding history and predicts, for $k=2,\ldots,F$,
\begin{equation}
\hat z_{t+k}
=f_\theta\bigl(\sg[\tilde z_{t+k-K:t+k-1}],\,a_{t+k-1},\ell_{t+k}\bigr).
\label{eq:rollout-prediction}
\end{equation}
Here, $\tilde z_j=z_j$ for $j\leq t$ and $\tilde z_j=\hat z_j$ afterward.
Stop-gradient $\sg$ prevents gradients from propagating across prediction calls.
Fine-tuning minimizes
\begin{equation}
\mathcal L_{\mathrm{train}}=\frac{1}{F}\left[
\mathcal L_{\mathrm{TF}}+\sum_{k=2}^{F}d(\hat z_{t+k},z_{t+k})
\right].
\label{eq:rollout}
\end{equation}
The first rollout prediction is supervised within $\mathcal L_{\mathrm{TF}}$; $F=1$ recovers TF-only training.
All targets remain real-image features even when history contains predictions.

\subsection{Closing the observation-action loop}
\label{sec:closedloop}

Real observations initialize feature history and memory.
The controller executes $H$'s plan, updating ego pose, $a_t$, and $\ell_{t+1}$.
Predictions feed $H$ and subsequent history without further real-image refresh; $H$ updates memory through \cref{eq:head}.

\section{Evaluation Setup}
\label{sec:protocol}

We evaluate frozen UniAD~\cite{uniad} on nuScenes~\cite{nuscenes}, frozen camera-only Latent TransFuser on OpenScene through NAVSIM~\cite{navsim}, and an in-house closed-loop benchmark.
Open-loop tests measure agreement with real-image plans, while closed-loop tests measure consistency between simulated and real-vehicle execution.

\paragraph{Implementation.}
The nuScenes predictor trains on the training split and supplies six-camera feature pyramids before frozen BEVFormer~\cite{bevformer}.
The OpenScene variant predicts Latent TransFuser's final fused BEV and uses a TF-trained checkpoint with autoregressive inference.
We train the in-house \paper feature predictor on 15 million clips.
Implementation details are in the supplementary material.

\paragraph{Planning consistency.}
Following FlowSim~\cite{flowsim}, we compare plans with the same frozen model's real-image plan at each target frame.
Plan ADE/FDE are the mean/final distances between corresponding waypoints.
Observation offset $\Delta t$ denotes the duration of generated observations, distinct from the planned trajectory horizon.
Ego motion and scene conditions follow the log.
Our nuScenes evaluation uses 3,878 matched targets per offset from 150 validation scenes, with valid geometry at every offset and non-empty reference detections.

\paragraph{Baselines.}
SplatAD~\cite{splatad}, OmniRe~\cite{omnire}, and StreetGaussian~\cite{streetgs} render images for the frozen encoder at all four nuScenes offsets (\cref{tab:public-main}).
On OpenScene, Latent TransFuser is a single-frame planner without streaming temporal history, so these rendering baselines process each target frame independently and are reported only at $\Delta t=0.5$\,s (\cref{tab:navsim-main}).
BEV warp transforms the last real BEV by logged ego motion under the same downstream-history protocol.
FlowSim predicts post-fusion latents: autoregressive (AR) mode recursively consumes predictions, while variable-horizon (VH) mode predicts targets from real anchors.
We use published FlowSim planning scores for both datasets~\cite{flowsim}. Relative differences in planning error compare averages over different target sets.
The in-house baselines are 3DGS-in-house and its defloater variant, which uses a diffusion model to repair rendered images before encoding.

\paragraph{Closed-loop execution.}
Public datasets lack real-vehicle executions of the evaluated models, so human-driven references would conflate simulation error with differences in driving decisions.
We therefore evaluate 60 in-house driving scenes using recorded real-vehicle trajectories from the same end-to-end model.
Surrounding agents follow recorded tracks.
Trajectory ADE/FDE, lateral/longitudinal error, final speed error (FVE), and final/average heading error (FYE/AYE) measure agreement with that real-vehicle execution.

\paragraph{Visual feature fidelity, efficiency, and ablations.}
Feature L1 and cosine similarity use 761 matched targets per offset from 30 reconstructed nuScenes scenes, retaining all native-grid tokens and averaging equally across cameras, targets within scenes, scenes, and P3--P6.
Latency separates rendering/prediction, encoding, and defloater stages, excluding downstream planning and control.
Ablations use the same Plan ADE/FDE protocol to compare conditioning, prediction interface, and training variants with Full (rollout) (\cref{tab:public-ablation}).

\begin{table*}[t]
\centering
\caption{\textbf{Planning consistency and observation latency on nuScenes.}
Plan ADE/FDE (m) measure agreement with real-image UniAD plans. We evaluate 3,878 matched targets per offset across 150 validation scenes.
$^\dagger$\,FlowSim reports planning errors on 3,858 frames from the same split and a VH prediction time of 0.040\,s~\cite{flowsim}.
$\Delta t$ denotes the observation offset, distinct from the planning horizon.
UniAD's streaming temporal history can carry observation errors into later updates, allowing planning discrepancies to accumulate even when each frame is rendered independently.
Observation latency (s/step) includes rendering or feature prediction and image encoding, but excludes downstream planning and control.
Lower is better.}
\label{tab:public-main}
\footnotesize
\setlength{\tabcolsep}{2.5pt}
\renewcommand{\arraystretch}{1.15}
\begin{tabular*}{\textwidth}{@{\extracolsep{\fill}}l*{11}{r}@{}}
\toprule
& \multicolumn{8}{c}{Open-loop planning consistency}
& \multicolumn{3}{c}{Observation latency (s/step)} \\
\cmidrule(lr){2-9}\cmidrule(lr){10-12}
\multirow{2}{*}{Observation}
& \multicolumn{2}{c}{$\Delta t=0.5$\,s}
& \multicolumn{2}{c}{$1.5$\,s}
& \multicolumn{2}{c}{$2.5$\,s}
& \multicolumn{2}{c}{$4.0$\,s}
& \multirow{2}{*}{\makecell{Render/\\predict}}
& \multirow{2}{*}{Encoder} & \multirow{2}{*}{Total} \\
\cmidrule(lr){2-3}\cmidrule(lr){4-5}\cmidrule(lr){6-7}\cmidrule(lr){8-9}
& \makecell{ADE\\(m)} & \makecell{FDE\\(m)} & \makecell{ADE\\(m)} & \makecell{FDE\\(m)} & \makecell{ADE\\(m)} & \makecell{FDE\\(m)} & \makecell{ADE\\(m)} & \makecell{FDE\\(m)}
& & & \\
\midrule
\multicolumn{12}{@{}l}{\textit{Render-based}} \\
SplatAD & 0.310 & 0.640 & 0.701 & 1.303 & 0.758 & 1.425 & 0.789 & 1.483 & 0.139 & 0.141 & 0.280 \\
OmniRe & 0.274 & 0.575 & 0.562 & 1.128 & 0.617 & 1.242 & 0.641 & 1.329 & 0.240 & 0.139 & 0.379 \\
StreetGaussian & 0.490 & 1.059 & 1.033 & 2.085 & 1.134 & 2.308 & 1.191 & 2.453 & 0.359 & 0.140 & 0.499 \\
\midrule
\multicolumn{12}{@{}l}{\textit{Render-free}} \\
BEV warp & 0.570 & 1.048 & 1.373 & 2.397 & 2.034 & 3.568 & 2.965 & 5.058 & -- & -- & -- \\
FlowSim AR$^\dagger$ & 0.480 & 0.920 & 0.670 & 1.320 & 0.740 & 1.420 & 0.770 & 1.450 & -- & -- & -- \\
FlowSim VH$^\dagger$ & 0.530 & 0.970 & 0.610 & 1.140 & 0.600 & 1.130 & 0.660 & 1.230 & 0.040 & -- & 0.040 \\
\paper & \textbf{0.165} & \textbf{0.340} & \textbf{0.279} & \textbf{0.582} & \textbf{0.362} & \textbf{0.759} & \textbf{0.454} & \textbf{0.977} & 0.028 & -- & \textbf{0.028} \\
\bottomrule
\end{tabular*}
\end{table*}

\begin{table*}[t]
\centering
\caption{\textbf{Planning consistency and observation latency on OpenScene with NAVSIM.}
Plan ADE/FDE (m) measure agreement with real-image plans from frozen camera-only Latent TransFuser. We evaluate \paper on 11,774 targets from 131 logs.
$^\dagger$\,FlowSim planning scores cover 6,332 targets from 147 logs~\cite{flowsim}.
$\Delta t$ denotes the observation offset, distinct from the planning horizon.
Rendering baselines are reported only at $\Delta t=0.5$\,s because this single-frame planner has no streaming history.
Observation latency (s/step) covers rendering/prediction and encoding, excluding downstream planning and control.
At $\Delta t=0.5$\,s, we quote the published AR latency and measure VH and \paper on the same device.
Lower is better.}
\label{tab:navsim-main}
\footnotesize
\setlength{\tabcolsep}{3.5pt}
\renewcommand{\arraystretch}{1.15}
\begin{tabular*}{\textwidth}{@{\extracolsep{\fill}}l*{9}{r}@{}}
\toprule
& \multicolumn{6}{c}{Open-loop planning consistency}
& \multicolumn{3}{c}{Observation latency (s/step)} \\
\cmidrule(lr){2-7}\cmidrule(lr){8-10}
\multirow{2}{*}{Observation}
& \multicolumn{2}{c}{$\Delta t=0.5$\,s}
& \multicolumn{2}{c}{$1.0$\,s}
& \multicolumn{2}{c}{$1.5$\,s}
& \multirow{2}{*}{\makecell{Render/\\predict}}
& \multirow{2}{*}{Encoder} & \multirow{2}{*}{Total} \\
\cmidrule(lr){2-3}\cmidrule(lr){4-5}\cmidrule(lr){6-7}
& \makecell{ADE\\(m)} & \makecell{FDE\\(m)} & \makecell{ADE\\(m)} & \makecell{FDE\\(m)} & \makecell{ADE\\(m)} & \makecell{FDE\\(m)} & & & \\
\midrule
\multicolumn{10}{@{}l}{\textit{Render-based}} \\
SplatAD & 0.807 & 1.938 & -- & -- & -- & -- & 0.103 & 0.009 & 0.112 \\
OmniRe & 0.614 & 1.606 & -- & -- & -- & -- & 0.238 & 0.010 & 0.248 \\
StreetGaussian & 0.923 & 2.403 & -- & -- & -- & -- & 0.353 & 0.009 & 0.362 \\
\midrule
\multicolumn{10}{@{}l}{\textit{Render-free}} \\
FlowSim AR$^\dagger$ & 0.380 & 1.000 & 0.490 & 1.310 & 0.550 & 1.470 & 0.060 & -- & 0.060 \\
FlowSim VH$^\dagger$ & 0.490 & 1.310 & 0.500 & 1.350 & 0.510 & 1.380 & 0.072 & -- & 0.072 \\
\paper & \textbf{0.293} & \textbf{0.743} & \textbf{0.364} & \textbf{0.924} & \textbf{0.421} & \textbf{1.073} & \textbf{0.014} & -- & \textbf{0.014} \\
\bottomrule
\end{tabular*}
\end{table*}

\begin{table*}[t]
\centering
\caption{\textbf{Closed-loop execution consistency and observation latency on the in-house benchmark.}
Errors compare simulated execution with recorded road-test execution of the same frozen driving model across 60 scenes.
ADE/FDE measure agreement between executed trajectories; Lat./Lon. denote lateral/longitudinal error, FVE final speed error, and FYE/AYE final/average heading error.
The defloater uses diffusion to repair rendered images before encoding.
Observation latency (s/step) excludes downstream planning and control; speedups are computed from unrounded timings.
Lower is better throughout.}
\label{tab:company-main}
\footnotesize
\setlength{\tabcolsep}{2.5pt}
\renewcommand{\arraystretch}{1.15}
\begin{tabular*}{\textwidth}{@{\extracolsep{\fill}}l*{11}{r}@{}}
\toprule
& \multicolumn{7}{c}{Closed-loop execution consistency}
& \multicolumn{4}{c}{Observation latency (s/step)} \\
\cmidrule(lr){2-8}\cmidrule(lr){9-12}
Observation
& \makecell{ADE\\(m)} & \makecell{FDE\\(m)} & \makecell{FVE\\(m/s)}
& \makecell{Lat.\\(m)} & \makecell{Lon.\\(m)}
& \makecell{FYE\\($^\circ$)} & \makecell{AYE\\($^\circ$)}
& \makecell{Render/\\predict} & Defloater & Encoder & Total \\
\midrule
3DGS-in-house & 0.964 & 2.945 & 1.255 & 0.292 & -- & 3.88 & 2.01 & 0.324 & - & 0.037 & 0.361 \\
\makecell[l]{3DGS-in-house +\\defloater} & 0.914 & 2.734 & 1.258 & \textbf{0.230} & 0.826 & 3.57 & 1.81 & 0.317 & 4.210 & 0.035 & 4.563 \\
\paper & \textbf{0.848} & \textbf{2.545} & \textbf{1.037} & 0.244 & \textbf{0.721} & \textbf{3.51} & \textbf{1.77} & \textbf{0.045} & - & - & \textbf{0.045} \\
\bottomrule
\end{tabular*}
\end{table*}

\section{Experiments}
\label{sec:experiments}

\subsection{Open-loop planning consistency}
\label{sec:public}
\begin{figure*}[t]
\centering
\includegraphics[width=\linewidth]{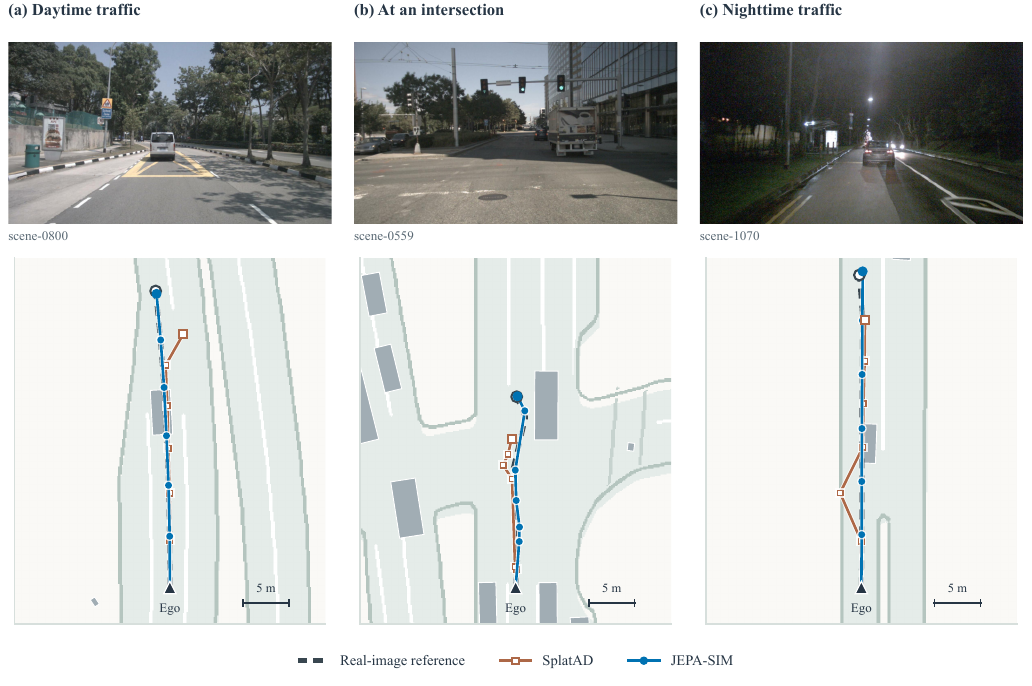}
\caption{\textbf{Open-loop planning consistency after 1.5\,s of observation updates.}
Top: real front-camera views. Bottom: frozen UniAD plans from real images (dashed gray), SplatAD renderings (copper squares), and \paper features (blue circles).
All branches start from the same real-image history and receive three updates from their respective observation sources ($\Delta t=1.5$\,s).
Each plotted plan contains six future waypoints spanning 3\,s.
The overlays share a spatial scale, with HD maps and logged agent annotations for context.
In these selected examples, our plans remain closer to the real-image reference, while SplatAD plans are shorter or laterally displaced.}
\label{fig:planning-qualitative}
\end{figure*}

\paragraph{nuScenes.}
\paper has the lowest Plan ADE/FDE at every offset in \cref{tab:public-main}.
At 4.0\,s, ADE/FDE are 29.2\%/26.5\% lower than OmniRe, the strongest rendering baseline.
Our ADE/FDE are 31.2\%/20.6\% lower than the published FlowSim VH values at 4.0\,s. Our ADE is 84.7\% lower than BEV warp.
In the selected examples of \cref{fig:planning-qualitative}, our plans stay closer to the reference, while SplatAD plans shorten or shift laterally.

\paragraph{OpenScene.}
\label{sec:navsim-results}
With camera-only Latent TransFuser (\cref{tab:navsim-main}), our ADE at 0.5\,s is 22.9\% lower than the published FlowSim AR value.
At 1.5\,s, our ADE/FDE are 17.5\%/22.2\% lower than the published FlowSim VH values.

\subsection{Closed-loop execution consistency}
\label{sec:closed-results}
\begin{figure*}[t]
\centering
\includegraphics[width=\linewidth]{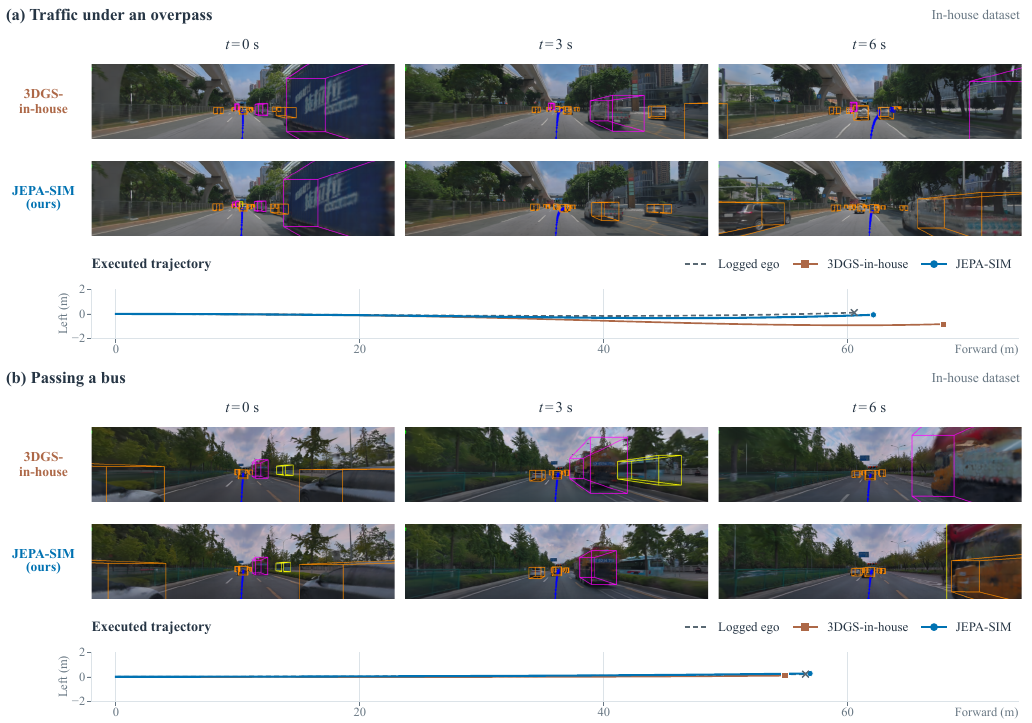}
\caption{\textbf{Closed-loop execution consistency in two in-house examples.}
Snapshots at $t=0$, 3, and 6\,s show (a) traffic under an overpass and (b) passing a bus.
RGB backgrounds are 3DGS-in-house renderings at each method's executed pose; they serve only as visualization for \paper.
Image overlays show the frozen model's detections and planned trajectories at each displayed time.
The lower plots show trajectories actually executed over the full 6\,s interval in a common initial ego frame: copper squares for 3DGS-in-house, blue circles for \paper, and dashed gray (Logged ego) for the same model's recorded road-test trajectory.
\paper stays closer to this reference in both selected examples.}
\label{fig:company-closed-loop-sequence}
\end{figure*}

\paper has the lowest error on six of seven in-house execution metrics (\cref{tab:company-main}), reducing trajectory ADE/FDE by 12.0\%/13.6\% relative to 3DGS-in-house.
The defloater has lower lateral error than \paper (0.230 versus 0.244\,m).
The selected 6\,s rollouts in \cref{fig:company-closed-loop-sequence} show closer agreement with the same model's recorded road-test trajectories.

\subsection{Visual feature fidelity}
\label{sec:feature-distribution}
\begin{table}[t]
\centering
\caption{\textbf{Pre-fusion visual feature fidelity on nuScenes.}
L1 and cosine similarity against real-image features in native, unstandardized space, using 761 matched targets per offset from 30 scenes (\cref{sec:protocol}).
SplatAD encodes the same target renderings at every offset, hence its constant scores.
Best values are bold.}
\label{tab:feature-distribution}
\small
\setlength{\tabcolsep}{3pt}
\renewcommand{\arraystretch}{1.12}
\begin{tabular*}{\columnwidth}{@{\extracolsep{\fill}}crrrr@{}}
\toprule
\multirow{2}{*}{$\Delta t$ (s)}
& \multicolumn{2}{c}{L1 $\downarrow$}
& \multicolumn{2}{c}{Cosine $\uparrow$} \\
\cmidrule(lr){2-3}\cmidrule(lr){4-5}
& SplatAD & \paper & SplatAD & \paper \\
\midrule
0.5 & 2.970 & \textbf{2.038} & 0.563 & \textbf{0.789} \\
1.5 & 2.970 & \textbf{2.273} & 0.563 & \textbf{0.735} \\
2.5 & 2.970 & \textbf{2.374} & 0.563 & \textbf{0.710} \\
4.0 & 2.970 & \textbf{2.461} & 0.563 & \textbf{0.687} \\
\bottomrule
\end{tabular*}
\end{table}

\begin{figure*}[t]
\centering
\includegraphics[width=\linewidth]{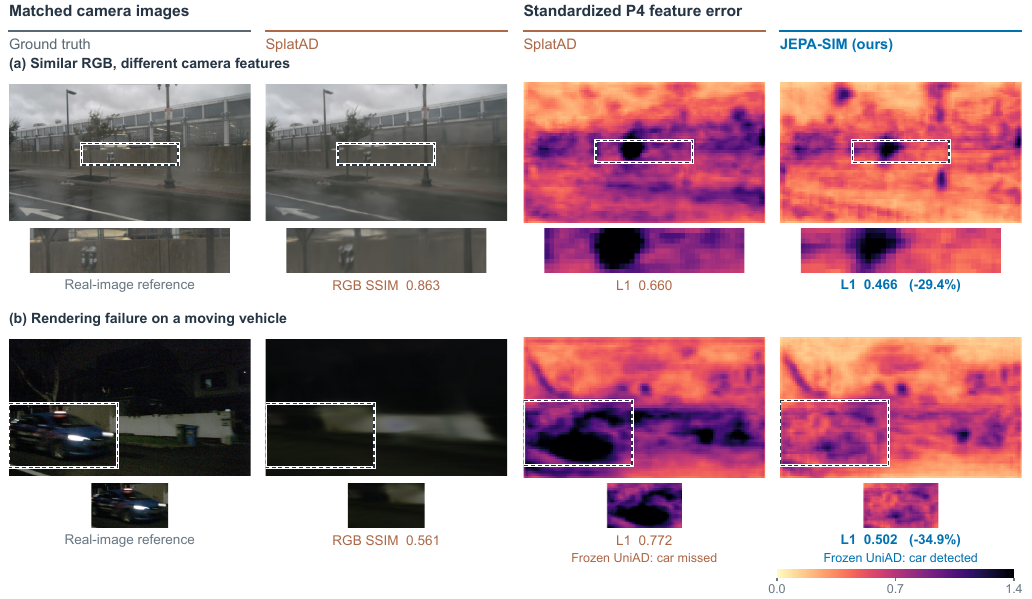}
\caption{\textbf{Visual feature fidelity and detection responses on nuScenes.}
(a) Similar RGB views accompany different camera-feature errors.
(b) The night-time rendering omits a passing vehicle; frozen UniAD detects it from \paper features but misses it with SplatAD input.
At $\Delta t=1.5$\,s, heatmaps show P4 L1 against real-image features after fixed training-channel standardization; lighter colors mean lower error under shared limits.}
\label{fig:public-qualitative}
\end{figure*}

\paper has lower raw-feature L1 and higher cosine similarity than SplatAD at every offset (\cref{tab:feature-distribution}), despite increasing rollout error.
At 1.5\,s, L1 drops from 2.970 to 2.273.
\Cref{fig:public-qualitative} shows feature errors behind similar RGB views and a night-time vehicle missed with SplatAD input but detected from our features.
Per-level and standardized aggregate results are in the supplementary material.

\subsection{Inference efficiency}
\label{sec:efficiency}

Observation generation is $10.0\times$ faster than SplatAD on nuScenes (\cref{tab:public-main}).
On OpenScene, single-step BEV prediction is $5.1\times$ faster with \paper than with FlowSim VH at $\Delta t=0.5$\,s (14.14 vs.\ 72.24\,ms, \cref{tab:navsim-main}).
We report median wall-clock time over 11,454 calls per model with inputs already on the same PPU-ZW810E (batch size 1, FP32).
In-house, speedups are approximately $8.1\times$ over 3DGS-in-house and $102.3\times$ over its defloater variant (\cref{tab:company-main}).

\subsection{Ablation studies}
\label{sec:analysis}
\begin{table*}[t]
\centering
\caption{\textbf{Ablations of conditioning, prediction interface, and rollout training on nuScenes.}
Plan ADE/FDE (m) measure agreement with frozen UniAD's real-image reference plans at observation offset $\Delta t$.
Full (rollout) predicts pre-fusion camera features and uses rollout fine-tuning; each variant changes the indicated component.
Direct BEV prediction targets post-fusion BEV features, while TF-only training omits rollout fine-tuning.
Lower is better; best results in each column are bold.}
\label{tab:public-ablation}
\footnotesize
\setlength{\tabcolsep}{4pt}
\renewcommand{\arraystretch}{0.95}
\begin{tabular*}{\textwidth}{@{\extracolsep{\fill}}l*{8}{r}@{}}
\toprule
\multirow{2}{*}{Configuration}
& \multicolumn{2}{c}{$\Delta t=0.5$\,s}
& \multicolumn{2}{c}{$1.5$\,s}
& \multicolumn{2}{c}{$2.5$\,s}
& \multicolumn{2}{c}{$4.0$\,s} \\
\cmidrule(lr){2-3}\cmidrule(lr){4-5}\cmidrule(lr){6-7}\cmidrule(lr){8-9}
& ADE & FDE & ADE & FDE & ADE & FDE & ADE & FDE \\
\midrule
w/o visual features & 0.374 & 0.774 & 0.483 & 1.010 & 0.512 & 1.076 & 0.526 & 1.107 \\
w/o layout conditioning & 0.192 & 0.388 & 0.332 & 0.684 & 0.433 & 0.886 & 0.545 & 1.129 \\
Single-frame context & 0.174 & 0.356 & 0.294 & 0.608 & 0.369 & 0.773 & 0.464 & 0.993 \\
w/o map conditioning & 0.174 & 0.348 & 0.289 & 0.784 & 0.373 & 0.892 & 0.459 & 0.988 \\
Direct BEV prediction & 0.459 & 0.851 & 1.038 & 1.900 & 1.491 & 2.705 & 2.059 & 3.729 \\
TF-only training & \textbf{0.164} & \textbf{0.340} & 0.287 & 0.604 & 0.397 & 0.841 & 0.530 & 1.141 \\
Full (rollout) & 0.165 & \textbf{0.340} & \textbf{0.279} & \textbf{0.582} & \textbf{0.362} & \textbf{0.759} & \textbf{0.454} & \textbf{0.977} \\
\bottomrule
\end{tabular*}
\end{table*}

Visual history and layout are complementary (\cref{tab:public-ablation}).
Removing visual features more than doubles both errors at 0.5\,s; removing layout increases ADE by 20.0\% at 4.0\,s.
Single-frame context and map removal increase both errors at every offset.
Map removal raises FDE most at 1.5\,s (0.582 to 0.784\,m).

\textbf{Prediction target.}
Pre-fusion camera features outperform direct post-fusion BEV prediction at every offset, reducing ADE/FDE by 78.0\%/73.8\% at 4.0\,s.
This supports retaining the frozen model's fusion and memory updates.

\textbf{Rollout training.}
TF-only training and Full (rollout) yield similar errors at 0.5\,s.
Rollout fine-tuning lowers both errors from 1.5\,s onward, reducing ADE/FDE by 14.3\%/14.4\% at 4.0\,s.
Training on predicted histories thus limits error accumulation.

\section{Limitations}
\label{sec:limitations}

\paper depends on the driving model's encoder interface and privileged scene layouts.
Our agents follow recorded tracks; reactive traffic requires an external behavior model.
Features offer no direct RGB inspection, and prediction errors accumulate during rollouts.
Agreement with recorded real-vehicle executions of the evaluated model does not establish counterfactual physical fidelity or real-world safety.

\section{Conclusion}
\label{sec:conclusion}

\paper predicts observations at a frozen driving model's feature interface.
Training on real and predicted histories supports recurrent observation-action updates.
It improves open-loop planning consistency with UniAD and Latent TransFuser and achieves the lowest error on six of seven in-house execution metrics against recorded model trajectories.
Observation generation is faster across all three configurations.

\section*{LLM Usage Statement}
We used GPT-6 Astra through OpenAI Codex to assist with manuscript preparation and implementation. For writing and editing, the authors supplied initial drafts, and the LLM refined the language and adjusted the logical organization. For related work and citations, the authors provided a set of papers, which the LLM used as starting points for web searches to identify additional literature. For code and implementation, the authors specified the algorithms, the LLM produced initial code, and the authors reviewed and revised it. The authors designed the experiments, while the LLM wrote scripts to execute tests and compute result statistics. For figures and tables, the authors provided initial ideas, the LLM generated drafts, and the authors refined the final versions. The authors take full responsibility for the final manuscript, implementation, and reported results.

{
    \small
    \bibliographystyle{plainnat}
    \bibliography{main}
}
\clearpage
\appendix
\renewcommand{\thefigure}{S\arabic{figure}}
\renewcommand{\thetable}{S\arabic{table}}
\renewcommand{\theequation}{S\arabic{equation}}
\setcounter{figure}{0}
\setcounter{table}{0}
\setcounter{equation}{0}
\renewcommand{\theHfigure}{supp.\arabic{figure}}
\renewcommand{\theHtable}{supp.\arabic{table}}
\renewcommand{\theHequation}{supp.\arabic{equation}}
{\sffamily\bfseries\fontsize{19.4}{21}\selectfont Appendix\par}
\suppressfloats[t]
This supplement contains four parts.
\Cref{sec:supp-implementation} specifies the in-house base predictor, its training and deployment, and the public-benchmark adaptations underlying \cref{sec:method,sec:protocol}.
\Cref{sec:supp-inhouse} extends the in-house experiments with open-loop planning against logged trajectories and six additional closed-loop cases.
\Cref{sec:supp-feature-distribution} provides the per-level and standardized feature analysis referenced in \cref{sec:feature-distribution}.
\Cref{sec:supp-gallery-scenes} adds visual evidence for the input and conditioning ablations in \cref{sec:analysis}.
Figure and table numbers prefixed by S refer to this supplement; other
references point to the main paper.

\section{Predictor architecture, training, and interfaces}
\label{sec:supp-implementation}

\begin{figure*}[t]
\centering
\includegraphics[width=\linewidth]{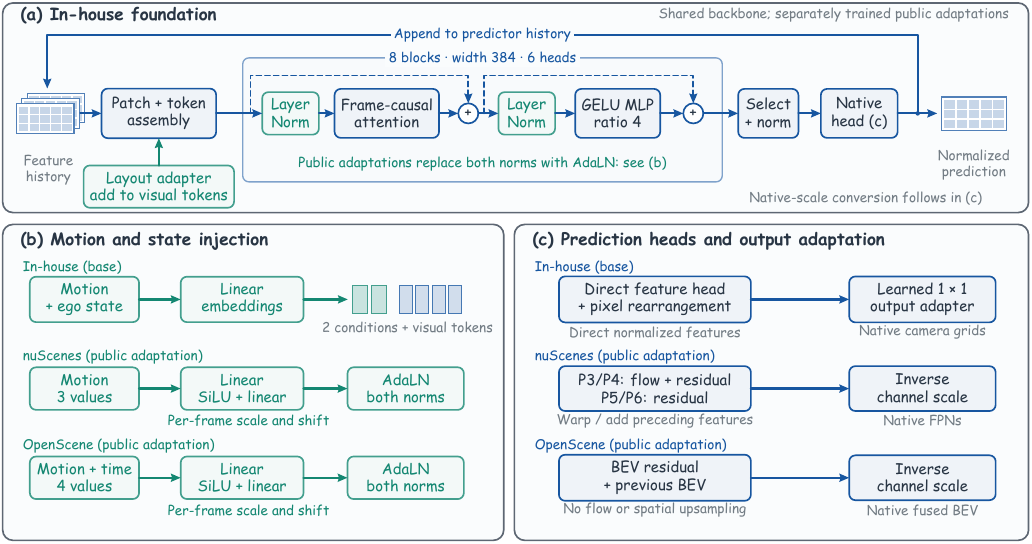}
\caption{\textbf{Public-benchmark adaptations build on the in-house predictor.}
(a) The in-house base uses eight frame-causal blocks, width 384, six heads, and residual additions (+); selection retains visual tokens before final normalization.
(b) In-house prepends motion/state tokens; the public adaptations replace both block normalizations with motion-conditioned AdaLN.
(c) Each implementation reconstructs its host's feature interface.
Adaptations are trained separately.
Blue denotes prediction, green conditions; dashed paths are residual connections.
Grids are schematic.}
\label{fig:supp-predictor}
\end{figure*}

\begin{figure*}[t]
\centering
\includegraphics[width=\linewidth]{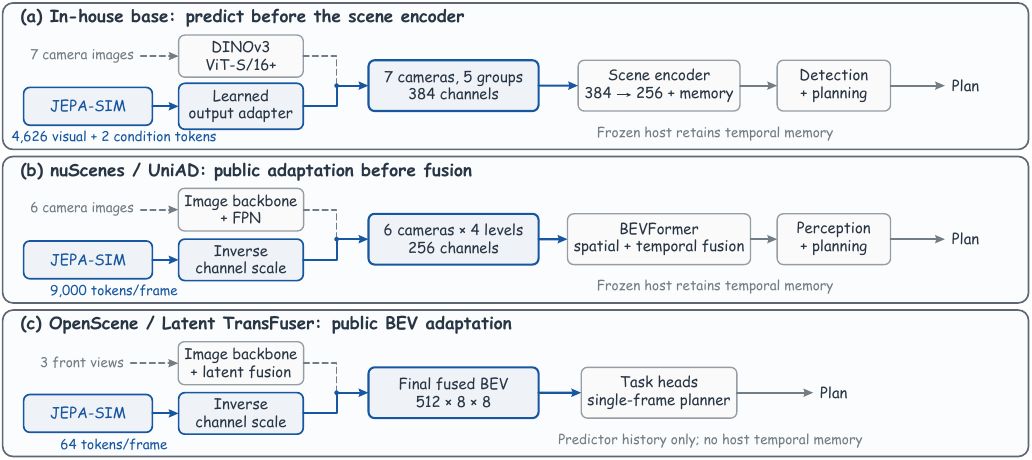}
\caption{\textbf{The in-house feature interface extends to public driving stacks.}
(a) The in-house base predicts camera features before the scene encoder.
(b) The nuScenes adaptation predicts FPNs before BEVFormer.
(c) The OpenScene adaptation predicts fused BEV before task heads.
Blue paths inject predictions after inverse standardization or a learned output adapter.
Dashed gray paths provide real-image features for initialization and reference; gray downstream modules retain temporal memory where shown.
Tensor sizes omit the batch dimension; predictor-internal differences are detailed in \cref{fig:supp-predictor}.}
\label{fig:supp-interfaces}
\end{figure*}

We first developed and validated \paper on the in-house driving system.
The nuScenes and OpenScene versions adapt this base design for comparison with public-benchmark baselines.
We therefore describe the in-house architecture, training, and recurrent deployment first, then specify the public adaptations.
\Cref{fig:supp-predictor} separates the base transformer from the conditioning and output changes; \cref{fig:supp-interfaces} locates their outputs inside the frozen driving stacks.

\subsection{In-house base architecture}
\label{sec:supp-inhouse-architecture}

\paragraph{Frozen camera-feature interface.}
The in-house predictor supplies the camera features consumed by the frozen driving model.
Its DINOv3~\cite{dinov3} ViT-S/16+ image backbone produces 384-channel features from seven cameras, organized into the five groups in \cref{tab:supp-inhouse-interface}.
Camera order, calibration, and spatial grids remain those expected by the host.
Predictions enter before the scene encoder, which projects channels from 384 to 256 and applies its six-layer scene transformer, temporal scene memory, and detection/planning heads.
The predictor therefore changes the observation source while the host retains its perception, memory updates, and planning computations.

\begin{table}[b]
\centering
\caption{\textbf{In-house feature interface.} Each tensor has shape $[B,N,384,H,W]$, where $N$ is the camera count. Strides include the host's camera-specific downsampling.}
\label{tab:supp-inhouse-interface}
\small
\renewcommand{\arraystretch}{1.12}
\setlength{\tabcolsep}{4pt}
\begin{tabular*}{.79\linewidth}{@{\extracolsep{\fill}}lccc@{}}
\toprule
Camera group & $N$ & $H\times W$ & Stride \\
\midrule
Front wide & 1 & $24\times120$ & 16 \\
Front telephoto & 1 & $24\times56$ & 32 \\
Side fisheyes & 2 & $60\times80$ & 16 \\
Front/rear fisheyes & 2 & $30\times40$ & 32 \\
Rear pinhole & 1 & $38\times60$ & 32 \\
\bottomrule
\end{tabular*}
\end{table}

\paragraph{Visual tokenization.}
Each camera has a learned $2\times2$ patch embedding from its 384-channel native feature map to width 384.
The seven grids contain 18,504 native positions, reduced to 4,626 visual tokens per frame.
Learned camera embeddings identify the streams, and camera order is preserved when they are concatenated.
The native dimensions are divisible by two, so reconstruction restores each camera's grid without changing its sampling geometry.

\paragraph{Motion, ego state, and layout.}
The evaluated in-house base embeds $(\Delta x,\Delta y,\Delta z,\cos\Delta\psi,\sin\Delta\psi)$ and the two-dimensional speed/heading state with separate linear layers.
These become two condition tokens prepended to every frame's visual tokens.
Filled agent boxes and map polylines are projected into the calibrated camera views at the target ego pose.
A camera-specific layout adapter aligns each canvas with that camera's token grid and adds its output through a zero-initialized projection.
Layout thus conditions the spatial visual tokens, while the two prepended tokens carry motion and ego state.
With $K$ history frames, the transformer input has shape $[B,K\cdot4{,}628,384]$.
During closed-loop execution, the simulated ego pose determines the motion and layout projection; surrounding agents follow their logged tracks.

\paragraph{Transformer backbone.}
The base predictor has eight blocks, width 384, six attention heads of width 64, and GELU MLPs with hidden width 1,536.
For input tokens $X$, each block computes
\begin{align}
U&=X+\operatorname{Attention}(\operatorname{LN}_1(X)),\\
X'&=U+\operatorname{MLP}(\operatorname{LN}_2(U)).
\end{align}
Layer normalization uses $\epsilon=10^{-6}$.
Frame-causal attention lets condition and camera tokens interact within the current frame and with earlier frames, while excluding later frames.
Time, height, and width rotary position embeddings encode the token coordinates.
The token-conditioned base uses ordinary layer normalization; motion is not injected through AdaLN in this configuration.
Each input-time position predicts the next feature observation.

\paragraph{Native-grid prediction.}
After the eight blocks, the two condition tokens are discarded.
A final layer normalization and a shared linear $384\!\rightarrow\!1536$ projection operate on the remaining visual tokens.
Pixel rearrangement restores each $2\times2$ patch, yielding a 384-channel map at every native camera resolution.
This is a direct feature head, without a flow field or residual addition to the previous feature map.

\paragraph{Feature scale and frozen-host injection.}
Real-image targets and recurrent history use channel-wise layer normalization at each spatial position.
A learned shared $1\times1$ output adapter converts normalized predictions to the feature scale consumed by the frozen host.
The predictor's recurrent buffer keeps the normalized prediction before this adapter, while the host receives its converted output.
This distinction keeps recurrent prediction and downstream feature injection at their respective scales (\cref{fig:supp-predictor}(c)).

\subsection{In-house training and recurrent deployment}

\paragraph{Training data and optimization.}
The in-house corpus contains 15 million clips, as described in \cref{sec:protocol}.
The filled-layout training recipe uses 16-frame windows sampled at 200\,ms.
Targets come from the frozen image backbone, with L1 supervision on normalized features.
We use AdamW with $(\beta_1,\beta_2)=(0.9,0.999)$, weight decay 0.04, gradient clipping at 5, and bfloat16 training.
Training uses 128 accelerators with three clips per accelerator.
\Cref{tab:supp-inhouse-training} gives the configured schedules.

\begin{table}[t]
\centering
\caption{\textbf{In-house optimization schedules.}
The filled-layout recipe supplies the update-40,000 checkpoint used in the additional closed-loop cases and initializes sliding-window fine-tuning.}
\label{tab:supp-inhouse-training}
\small
\renewcommand{\arraystretch}{1.12}
\setlength{\tabcolsep}{3pt}
\begin{tabular*}{.79\linewidth}{@{\extracolsep{\fill}}lrrr@{}}
\toprule
Recipe & Update budget & Peak LR & Warm-up \\
\midrule
Filled layout & 60,000 & $8.5\times10^{-4}$ & 6,000 \\
Sliding window & 8,000 & $2.8\times10^{-4}$ & 1,400 \\
\bottomrule
\end{tabular*}
\end{table}

\paragraph{From growing history to a deployment window.}
The filled-layout recipe uses a growing history with two prediction steps.
The subsequent sliding-window recipe initializes from its update-40,000 checkpoint and fixes both the context length and prediction horizon at $K=8$ and $F=8$.
At each recurrent call, the oldest frame is dropped and the latest prediction is appended, with stop-gradient between calls.
The initial teacher-forced loss and subsequent prediction losses are averaged over the eight-step horizon, following the training construction in \cref{sec:training,fig:training-detail}.
The horizon stays at eight throughout this fine-tuning recipe; there is no horizon curriculum.
Both stages use linear warm-up and cosine learning-rate decay.

\paragraph{Two persistent histories.}
Real observations initialize the predictor history and the driving model's temporal memory.
After the controller executes a plan, the new ego pose updates motion and projected layouts for the next prediction.
The normalized prediction enters the predictor history; its adapted counterpart enters the frozen host, which updates its own temporal memory and generates a new plan.
Neither history receives further real-image refresh during the rollout.
These are distinct recurrent states: retaining frozen model weights does not freeze the host's memory.

\paragraph{Cached deployment.}
The latency configuration uses update 3,000 of a Transformer-XL-style fine-tuning variant, which reuses attention keys and values across prediction steps while retaining the same predictor architecture.
It prefills eight real frames, then predicts one frame per call while retaining keys and values for the latest seven frames.
Absolute temporal positions increase across calls, and a scene reset clears the cache.
This configuration is identified separately from the update-40,000 predictor used for the additional qualitative cases.

\subsection{Adaptations for public-benchmark comparison}
\label{sec:supp-public-adaptations}

The public versions retain the in-house backbone pattern: eight frame-causal blocks, width 384, six heads, and a GELU MLP ratio of four.
Each is trained separately for its host's feature space.
The changes concern feature tokenization, motion injection, native-grid prediction, and feature-scale conversion, as compared with the in-house base in \cref{fig:supp-predictor}(b,c).

\subsubsection{nuScenes / UniAD}

\paragraph{Input and tokenization adaptation.}
The nuScenes version replaces the six-camera, four-level, 256-channel FPN supplied to frozen UniAD 2.0 before BEVFormer.
We use the official UniAD 2.0 checkpoint released on Hugging Face.\footnote{\url{https://huggingface.co/OpenDriveLab/UniAD2.0_R101_nuScenes}}
Level-specific patch embeddings are shared across cameras, with learned camera and level embeddings.
The patch factors in \cref{tab:supp-feature-grids} align every stream to $15\times25$, giving $6\times4\times15\times25=9{,}000$ visual tokens per frame.
The standard context has $K=4$ observations at 0.5\,s intervals.
Anchors near the start of a scene use the available real context, up to four frames.

\begin{table}[b]
\centering
\caption{\textbf{The predictor reconstructs all native UniAD feature grids.}
Patch factors align every camera and level to a $15\times25$ token grid.
Padding added for tokenization is cropped from the output.}
\label{tab:supp-feature-grids}
\small
\renewcommand{\arraystretch}{1.12}
\setlength{\tabcolsep}{5pt}
\begin{tabular*}{.79\linewidth}{@{\extracolsep{\fill}}lccc@{}}
\toprule
Level & Native grid & Padded grid & Patch factor \\
\midrule
P3 & $116\times200$ & $120\times200$ & 8 \\
P4 & $58\times100$ & $60\times100$ & 4 \\
P5 & $29\times50$ & $30\times50$ & 2 \\
P6 & $15\times25$ & $15\times25$ & 1 \\
\bottomrule
\end{tabular*}
\end{table}

\paragraph{Conditioning adaptation.}
A linear layer embeds planar motion $(\Delta x,\Delta y,\Delta\psi)$.
Each block's SiLU--linear modulation head produces four 384-dimensional vectors for its two normalization layers:
\begin{equation}
\operatorname{AdaLN}_i(X)=(1+\gamma_i)\odot\operatorname{LN}_i(X)+\beta_i.
\end{equation}
Scale and shift are broadcast over all tokens of the same frame.
This replaces the in-house action/state tokens; ego status $q_t$ enters only the frozen host.
The three-channel $120\times200$ camera-space layout is pixel-unshuffled by eight into a $15\times25$ grid with 192 channels.
Three $3\times3$ convolutions use width 64, dilations 1, 2, and 4, and GELU; a zero-initialized $1\times1$ projection produces 384-dimensional layout tokens, added to all four levels of that camera.

\paragraph{Output and scale adaptation.}
Level-specific heads project each token to $256p^2$ values for patch factor $p$.
Pixel rearrangement and cropping undo padding and restore the native grids.
P3/P4 use learned two-dimensional flow and residual heads: bilinear backward sampling warps the preceding features, and the residual corrects them.
P5/P6 add a residual directly to the preceding features.
Flow heads project to $2p^2$ values, use border padding in sampling, and scale displacements by $32/s_\ell$ for FPN stride $s_\ell$.
Flow and residual output projections start at zero.
Fixed training-set channel statistics standardize history and targets; their inverse restores the native scale before UniAD.
L1 averages within each native level and gives the four levels equal weight, as in \cref{eq:feature-loss}.

\paragraph{Training configuration.}
Training uses 700 nuScenes training scenes with 28,130 annotated keyframes; validation scenes are excluded.
Fine-tuning uses camera sweeps for phase-shifted 2\,Hz sequences and interpolates box states between annotations.
AdamW uses the same $\beta$ values, weight decay, and gradient clipping as the in-house recipe, with eight accelerators and one clip per accelerator.
Predictor forwards use bfloat16; frozen-backbone forwards and feature-loss reductions use float32.
Learning rates use linear warm-up and cosine decay to 1\% of the peak.

\begin{table}[t]
\centering
\caption{\textbf{Training stages for the nuScenes accuracy model.}
The TF control and rollout model start from the same TF initialization and use the same fine-tuning update budget.}
\label{tab:supp-training}
\small
\renewcommand{\arraystretch}{1.12}
\setlength{\tabcolsep}{4pt}
\begin{tabular*}{.79\linewidth}{@{\extracolsep{\fill}}lrrr@{}}
\toprule
Stage & Updates & Peak LR & Warm-up \\
\midrule
TF initialization & 12,000 & $3\times10^{-4}$ & 500 \\
TF control & 6,000 & $10^{-4}$ & 300 \\
Rollout fine-tuning & 6,000 & $10^{-4}$ & 300 \\
\bottomrule
\end{tabular*}
\end{table}

TF initialization uses five-frame clips, with each four-frame prefix supervising its next-frame targets.
The TF control and rollout model start from this initialization and each receive 6,000 further updates (\cref{tab:supp-training}).
Rollout fine-tuning uses $F=2$ initially, $F=4$ from update 1,000, and $F=8$ from update 2,000, with $K+8=12$ frames at the final horizon.
The initial causal pass averages the losses from its $K$ TF positions; its final prediction starts the recurrent chain.
Subsequent predictions enter a sliding history with stop-gradient, and the initial TF loss and remaining $F-1$ losses are averaged.
The frozen host retains its own temporal memory during autoregressive evaluation.

\subsubsection{OpenScene / Latent TransFuser}

\paragraph{Compact post-fusion interface.}
For the OpenScene comparison in \cref{tab:navsim-main}, frozen camera-only Latent TransFuser stitches three front views and produces a final fused BEV tensor $[B,512,8,8]$.
The adaptation predicts this tensor before the task heads, so target image encoding and camera--latent fusion are bypassed at generated steps.
A $1\times1$ projection maps 512 channels to width 384, giving 64 tokens per frame and 256 for $K=4$.
The backbone retains eight blocks, six heads, frame-causal attention, and time/height/width RoPE.
The single-frame planner has no streaming memory, so only predictor history persists.

\paragraph{Conditioning and output adaptations.}
Motion $(\Delta x,\Delta y,\Delta\psi,\Delta t)$ passes through a linear $4\!\rightarrow\!384$ embedding and conditions both normalizations via AdaLN, with $\Delta t=0.5$\,s.
The six-channel layout combines target-time agent/map projections with source-time boxes projected into the target views.
Panorama coordinates are adaptively averaged to $8\times8$; separate $3\times3$ input convolutions map the two three-channel groups to width 64, sum their outputs, and feed the dilated GELU stack and zero-initialized projection.
This provides learned BEV conditioning rather than a geometric camera-to-BEV lift.
Final normalization and a linear $384\!\rightarrow\!512$ head predict a residual added to the previous BEV.
There is no flow head or spatial upsampling.
Fixed training-channel statistics normalize history and targets, with inverse scaling before the task heads.

\paragraph{Training and evaluation checkpoint.}
The main-paper result uses the TF checkpoint at update 45,495, evaluated autoregressively.
Training uses 96,031 five-frame windows from 1,190 logs and 152,431 cached real-image BEVs.
Four context positions supervise their next-frame targets with L1 averaged over time, channels, and positions.
We use eight accelerators, one clip each, AdamW with $(\beta_1,\beta_2)=(0.9,0.999)$ and weight decay 0.04, peak learning rate $3\times10^{-4}$, 1,896 warm-up updates, and cosine decay to 1\% of the peak.
Gradient clipping is 1 and training uses float32.
Evaluation covers 11,774 targets in 131 camera-complete test logs, each with four valid real context frames.
Predictions recur at 0.5\,s intervals with logged motion/layout conditions; Plan ADE/FDE average over targets against real-image plans from the frozen host.

\clearpage
\suppressfloats[t]
\section{Additional in-house experiments}
\label{sec:supp-inhouse}

The main paper evaluates consistency with the frozen driving model's road-test execution.
We supplement that result in two ways: open-loop planning isolates the effect of the observation source at logged poses, and additional closed-loop sequences show how discrepancies evolve after the model executes its own plans.

\subsection{Open-loop planning near the real-feature baseline}
\label{sec:supp-inhouse-open-loop}

This study tests how closely predicted observations recover planning with ground-truth (GT) real-image features at logged ego poses.
It also compares real and generated feature histories before rollout fine-tuning, complementing the recurrent-training analysis in \cref{sec:training,sec:analysis}.

\paragraph{Evaluation set and reference.}
\Cref{tab:supp-inhouse-open-loop} reports an additional in-house study on 60 takeover clips spanning five scenario categories.
Each clip uses a 12\,s window starting 8\,s before takeover.
The ego vehicle follows its logged poses, and the driving model is held fixed while the observation source changes.
Here, ADE and FDE compare the resulting plans with the logged ego trajectory.
This reference differs from the same model's real-image plans used by the public Plan ADE/FDE protocol in \cref{sec:protocol}.
The real-image-feature branch can therefore have nonzero error because its predicted plan need not coincide with the logged trajectory.
FDE at 1, 2, and 3\,s denotes future planning horizons, rather than the observation offsets used in the public benchmarks.
The reported means weight scenario categories by their clip counts.

\begin{table}[!htb]
\centering
\caption{\textbf{In-house open-loop planning on 60 takeover clips.}
ADE/FDE measure error against logged ego trajectories, in meters, and are aggregated by clip count.
FDE subscripts denote future planning horizons.
TF denotes teacher-forced evaluation; both \paper rows precede multi-step rollout fine-tuning.
Lower is better; column minima are bold.}
\label{tab:supp-inhouse-open-loop}
\footnotesize
\setlength{\tabcolsep}{2pt}
\renewcommand{\arraystretch}{1.15}
\begin{tabular*}{\columnwidth}{@{\extracolsep{\fill}}lrrrr@{}}
\toprule
Observation / evaluation & ADE & FDE$_{1\mathrm{s}}$ & FDE$_{2\mathrm{s}}$ & FDE$_{3\mathrm{s}}$ \\
\midrule
Real-image features (TF) & \textbf{0.713} & \textbf{0.078} & \textbf{0.287} & \textbf{0.698} \\
3DGS-in-house (TF) & 1.269 & 0.130 & 0.570 & 1.338 \\
\paper (single-step TF) & 0.743 & 0.083 & 0.312 & 0.736 \\
\paper (autoregressive) & 1.259 & 0.133 & 0.563 & 1.306 \\
\bottomrule
\end{tabular*}
\end{table}

\paragraph{Observation source and history.}
The real-image branch uses features extracted from recorded camera images; 3DGS-in-house uses features extracted from online rendered images at logged poses.
In teacher-forced (TF) evaluation, \paper predicts the current features from real feature history.
In autoregressive evaluation, its previous predictions supply the feature history.
Both \paper rows were evaluated before multi-step rollout fine-tuning; they characterize the effect of recursively using a predictor trained on real feature histories.

\paragraph{Single-step prediction approaches the GT-feature upper baseline.}
Single-step \paper reaches an ADE of 0.743\,m, compared with 0.713\,m for the real-image-feature branch and 1.269\,m for 3DGS-in-house.
The remaining ADE gap to real-image features is only 0.030\,m.
The FDE gaps are 0.005, 0.025, and 0.038\,m at the three planning horizons.
Thus, with real feature history, direct prediction nearly recovers the downstream planning performance available from real images.
The real-image branch is an empirical upper baseline for observation quality in this comparison, not a zero-error trajectory oracle.

\clearpage
\suppressfloats[t]
\subsection{Additional closed-loop cases}
\label{sec:supp-inhouse-closed-loop}

\begin{figure*}[htp]
\centering
\includegraphics[width=\linewidth]{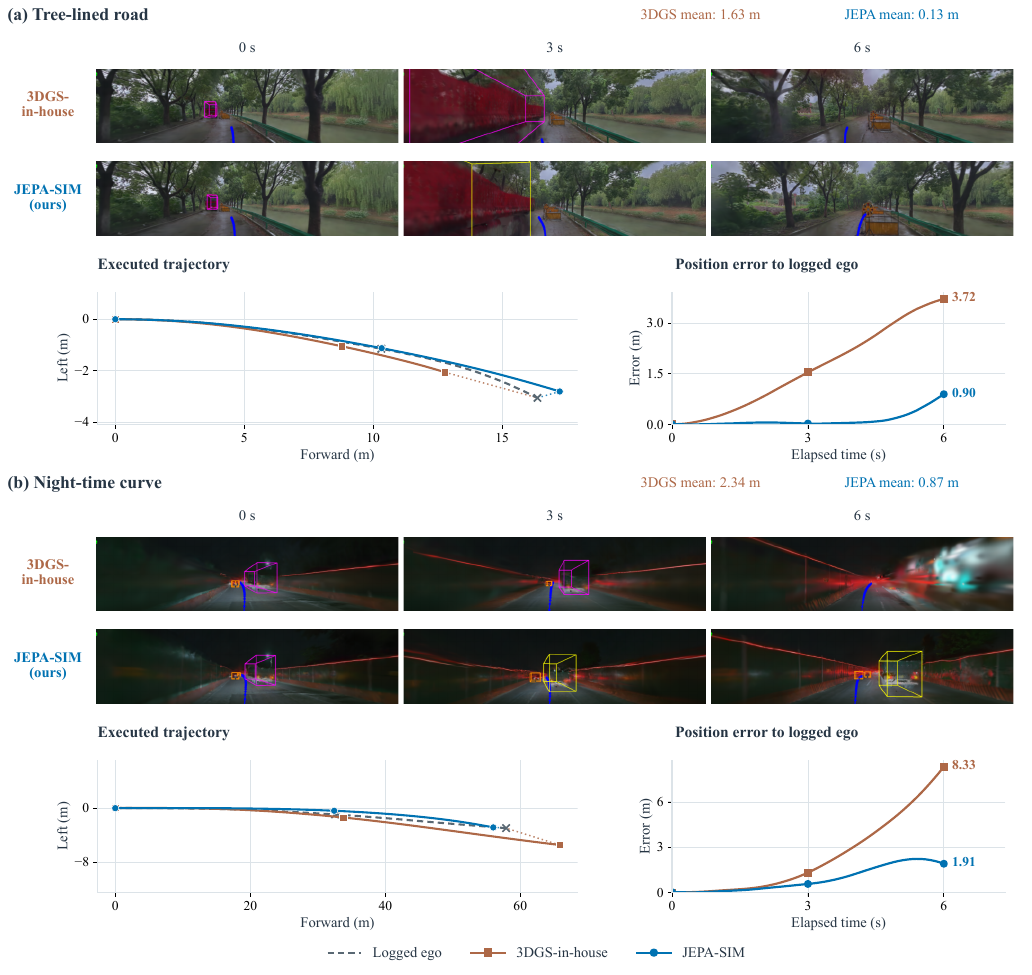}
\caption{\textbf{Closer execution on a tree-lined road and a night-time curve.}
Rows compare 3DGS-in-house and \paper at 0, 3, and 6\,s.
Plots show executed trajectories with equal spatial scaling and time-aligned position errors; labels report mean and final errors in meters.}
\label{fig:supp-inhouse-closed-1}
\end{figure*}

\begin{figure*}[p]
\centering
\includegraphics[width=\linewidth]{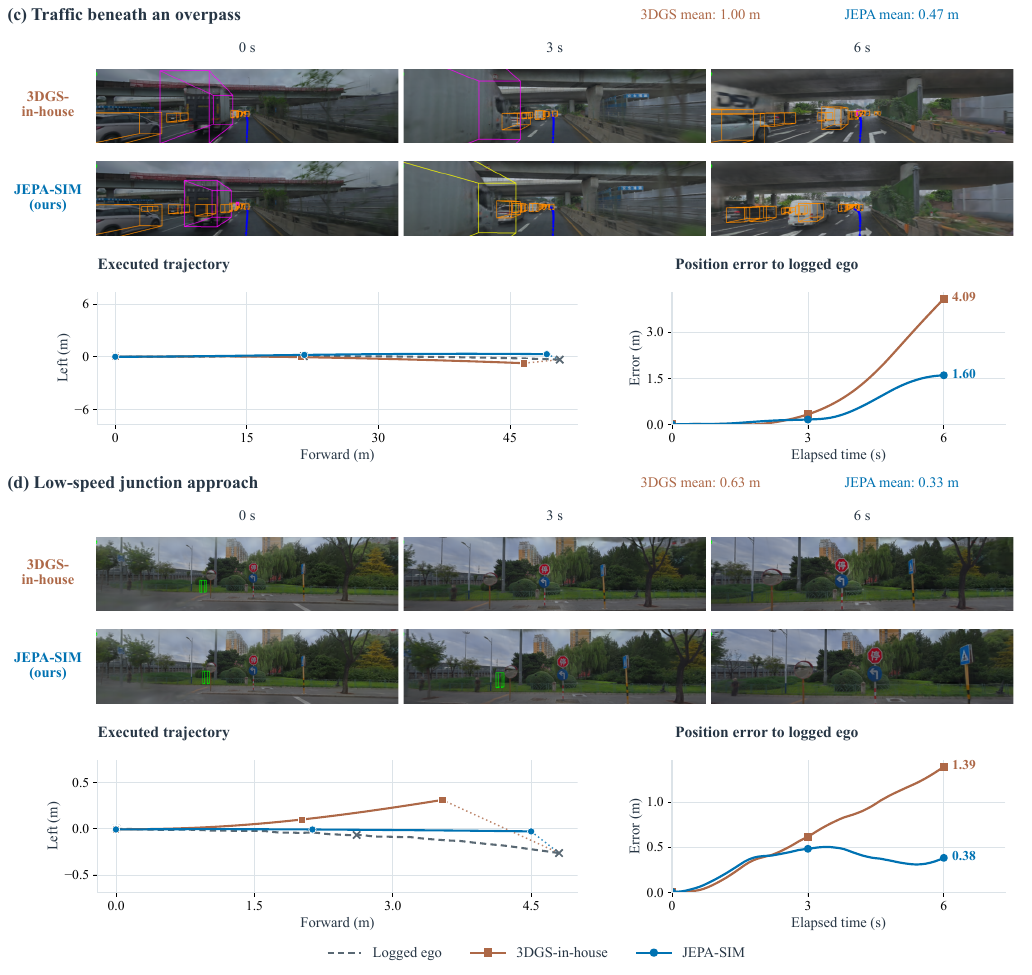}
\caption{\textbf{Closer execution beneath an overpass and at a low-speed junction.}
Colors, timestamps, and error definitions follow \cref{fig:supp-inhouse-closed-1}.}
\label{fig:supp-inhouse-closed-2}
\end{figure*}

\begin{figure*}[p]
\centering
\includegraphics[width=\linewidth]{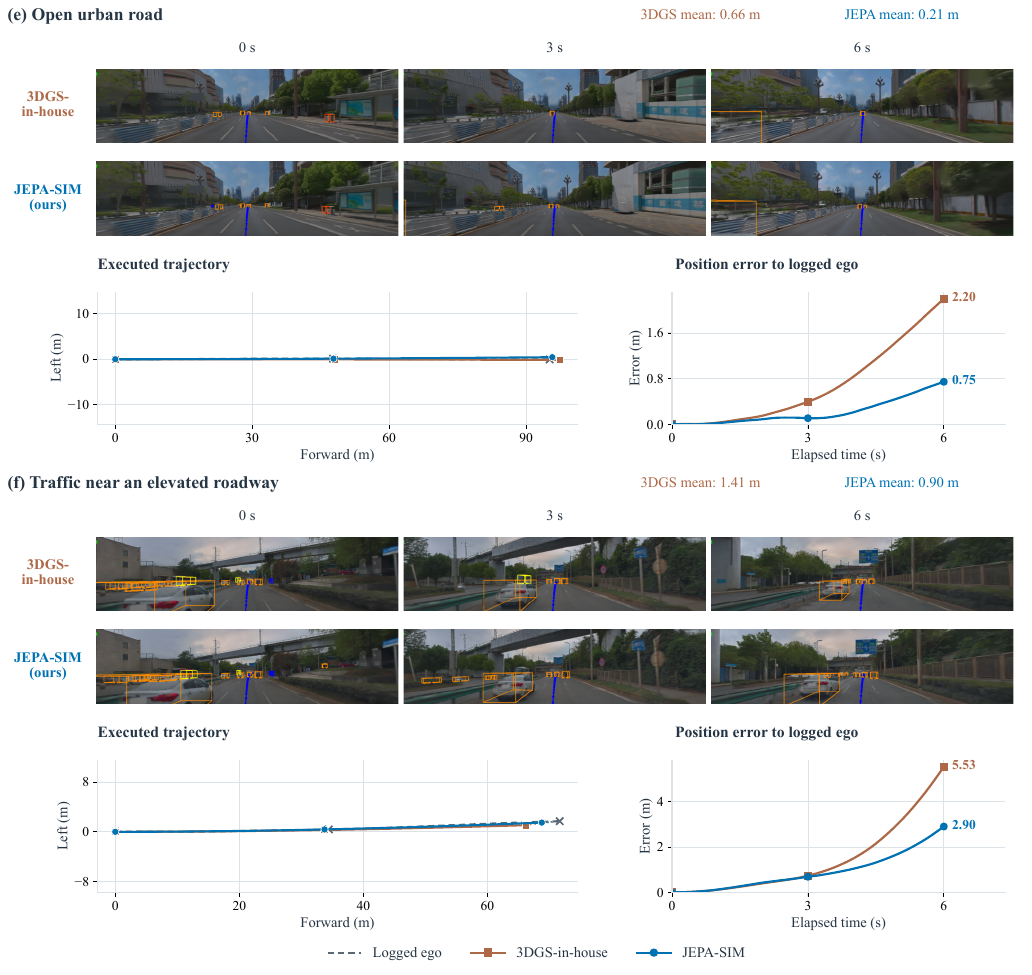}
\caption{\textbf{Closer execution on an urban road and near an elevated roadway.}
Colors, timestamps, and error definitions follow \cref{fig:supp-inhouse-closed-1}.}
\label{fig:supp-inhouse-closed-3}
\end{figure*}

\Cref{fig:supp-inhouse-closed-1,fig:supp-inhouse-closed-2,fig:supp-inhouse-closed-3} present six additional in-house examples beyond \cref{fig:company-closed-loop-sequence}.
With the same frozen driving model, \paper has lower mean and final position errors to the logged trajectory than 3DGS-in-house over these selected 6\,s intervals.
The plots show executed motion, while RGB views are rendered only for display.

\clearpage
\suppressfloats[t]
\section{Visual feature fidelity analysis}
\label{sec:supp-feature-distribution}

This section extends \cref{sec:feature-distribution} beyond the raw-feature average over P3--P6.
The per-level tables test whether that average hides a weaker level, while standardized features allow comparison after removing differences in channel scale.

\begin{table*}[htbp]
\centering
\begin{minipage}[t]{0.48\textwidth}
\centering
\caption{\textbf{L1 and cosine for fixed training-stat standardized features.}
NuScenes recon30; 761 matched targets per observation offset; scene-macro aggregation.
Both metrics use every native-grid token and are reported by FPN level.
S = SplatAD; F = \paper.}
\label{tab:feature-distribution-standardized}
\footnotesize
\setlength{\tabcolsep}{5pt}
\begin{tabular}{@{}ll*{4}{r}@{}}
\toprule
& & \multicolumn{2}{c}{L1$\downarrow$} & \multicolumn{2}{c}{Cosine$\uparrow$} \\
\cmidrule(lr){3-4}\cmidrule(lr){5-6}
$\Delta t$ (s) & Level & S & F & S & F \\
\midrule
0.5 & P3 & 0.656 & 0.485 & 0.495 & 0.712 \\
0.5 & P4 & 0.616 & 0.436 & 0.512 & 0.758 \\
0.5 & P5 & 0.609 & 0.435 & 0.452 & 0.713 \\
0.5 & P6 & 0.556 & 0.347 & 0.543 & 0.827 \\
\midrule
1.5 & P3 & 0.656 & 0.524 & 0.495 & 0.659 \\
1.5 & P4 & 0.616 & 0.485 & 0.512 & 0.697 \\
1.5 & P5 & 0.609 & 0.486 & 0.452 & 0.632 \\
1.5 & P6 & 0.556 & 0.400 & 0.543 & 0.769 \\
\midrule
2.5 & P3 & 0.656 & 0.542 & 0.495 & 0.632 \\
2.5 & P4 & 0.616 & 0.506 & 0.512 & 0.667 \\
2.5 & P5 & 0.609 & 0.506 & 0.452 & 0.596 \\
2.5 & P6 & 0.556 & 0.421 & 0.543 & 0.742 \\
\midrule
4 & P3 & 0.656 & 0.558 & 0.495 & 0.606 \\
4 & P4 & 0.616 & 0.524 & 0.512 & 0.640 \\
4 & P5 & 0.609 & 0.523 & 0.452 & 0.564 \\
4 & P6 & 0.556 & 0.440 & 0.543 & 0.718 \\
\bottomrule
\end{tabular}
\end{minipage}\hfill
\begin{minipage}[t]{0.48\textwidth}
\centering
\caption{\textbf{L1 and cosine for raw features at the frozen model's feature interface.}
NuScenes recon30; 761 matched targets per observation offset; scene-macro aggregation.
Both metrics use every native-grid token and are reported by FPN level.
S = SplatAD; F = \paper.}
\label{tab:feature-distribution-raw}
\footnotesize
\setlength{\tabcolsep}{5pt}
\begin{tabular}{@{}ll*{4}{r}@{}}
\toprule
& & \multicolumn{2}{c}{L1$\downarrow$} & \multicolumn{2}{c}{Cosine$\uparrow$} \\
\cmidrule(lr){3-4}\cmidrule(lr){5-6}
$\Delta t$ (s) & Level & S & F & S & F \\
\midrule
0.5 & P3 & 3.500 & 2.587 & 0.605 & 0.787 \\
0.5 & P4 & 2.761 & 1.948 & 0.605 & 0.811 \\
0.5 & P5 & 1.308 & 0.934 & 0.465 & 0.719 \\
0.5 & P6 & 4.312 & 2.682 & 0.578 & 0.838 \\
\midrule
1.5 & P3 & 3.500 & 2.792 & 0.605 & 0.751 \\
1.5 & P4 & 2.761 & 2.167 & 0.605 & 0.765 \\
1.5 & P5 & 1.308 & 1.043 & 0.465 & 0.638 \\
1.5 & P6 & 4.312 & 3.091 & 0.578 & 0.784 \\
\midrule
2.5 & P3 & 3.500 & 2.889 & 0.605 & 0.733 \\
2.5 & P4 & 2.761 & 2.261 & 0.605 & 0.744 \\
2.5 & P5 & 1.308 & 1.087 & 0.465 & 0.603 \\
2.5 & P6 & 4.312 & 3.259 & 0.578 & 0.759 \\
\midrule
4 & P3 & 3.500 & 2.976 & 0.605 & 0.715 \\
4 & P4 & 2.761 & 2.343 & 0.605 & 0.724 \\
4 & P5 & 1.308 & 1.124 & 0.465 & 0.573 \\
4 & P6 & 4.312 & 3.403 & 0.578 & 0.737 \\
\bottomrule
\end{tabular}
\end{minipage}
\end{table*}

\begin{figure*}[t]
\centering
\includegraphics[width=\linewidth]{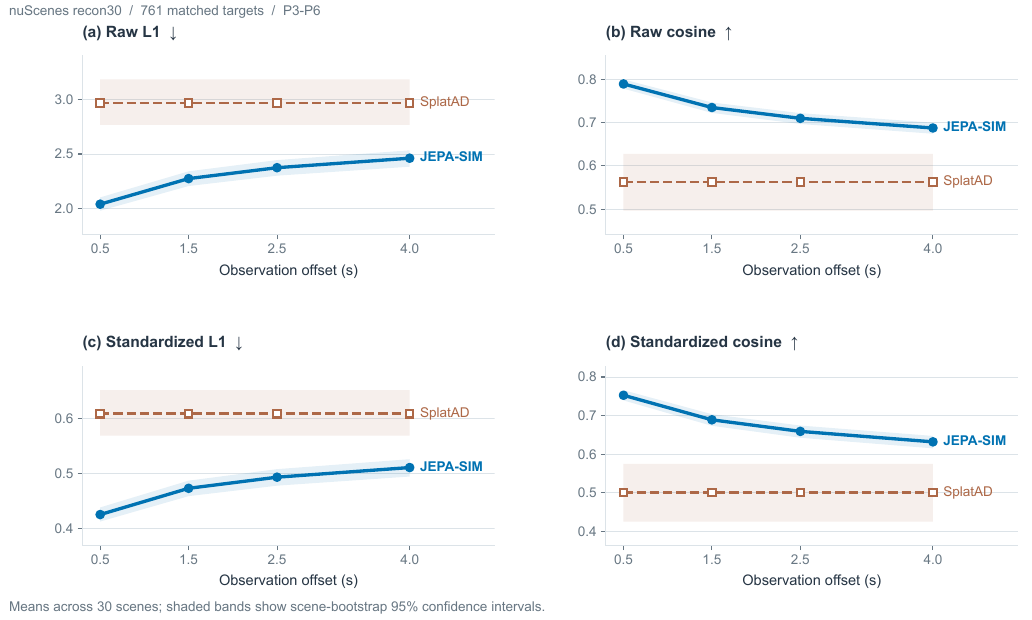}
\caption{\textbf{Direct prediction improves aligned feature metrics across observation offsets.}
Top: raw features at the frozen-stack interface. Bottom: features standardized with fixed training-set channel statistics.
Left: L1 averaged over channels and positions ($\downarrow$). Right: cosine similarity between aligned 256-channel vectors, averaged over positions ($\uparrow$).
All metrics include native padding and use the same 761 targets and six cameras, averaged equally across cameras, targets within each scene, 30 scenes, and P3--P6.
Blue circles denote \paper and copper squares denote SplatAD.}
\label{fig:feature-distribution-diagnostics}
\end{figure*}

\paragraph{Matched observations and feature spaces.}
We use the matched 30-scene, 761-target feature subset from \cref{sec:protocol}, with target tokens fixed across all four offsets.
Targets have valid temporal geometry at every tested offset and at least one real-image reference detection with score $\geq0.3$ in the $\pm50$\,m evaluation region.
Selection uses the reference branch, so a missed detection in a generated branch does not remove a target.
The experiment uses the frozen UniAD 2.0 image encoder from the official Hugging Face checkpoint (\cref{sec:supp-public-adaptations}) and the rollout-trained step-6000 predictor.
The independent feature extractor matches the driving model's feature interface elementwise at all four FPN levels.
For each target and offset, prediction starts at the corresponding logged anchor with up to four real context frames and then uses only its own predicted feature history.
Motion and full layouts follow the log; real-image features provide references only at logged poses.
Standardization uses the fixed training-channel statistics in \cref{sec:supp-implementation}.

\paragraph{Aligned feature metrics.}
L1 and cosine similarity compare each source with real-image features at the same target, camera, FPN level, and spatial position.
L1 averages absolute differences over all channels and spatial positions.
Cosine similarity is computed between the 256-dimensional feature vectors at each position and then averaged over the spatial grid.
Both metrics use every native-grid token, including the interface's native padding.
Tables~\ref{tab:feature-distribution-standardized} and~\ref{tab:feature-distribution-raw} separate standardized and raw features.
\Cref{fig:feature-distribution-diagnostics} compares both metrics across observation offsets.

\newpage
\paragraph{Aggregation and uncertainty.}
For each FPN level, scores are averaged equally over cameras and then over target frames within each scene.
All metrics are then averaged equally across 30 scenes; the main table and curves also equally average P3--P6.
Paired bootstrap intervals use 10,000 draws of whole scenes, seed 0.
The L1 and cosine results are descriptive comparisons.
Rendering features at a fixed logged target do not depend on the prediction offset, so SplatAD has the same scores at every offset; recurrent predictions depend on their starting anchor and prediction length.

\paragraph{Per-level behavior and rollout length.}
\paper has lower L1 and higher cosine similarity at every level and offset in both feature spaces (\cref{tab:feature-distribution-standardized,tab:feature-distribution-raw}).
The improvement in the main-paper average therefore spans the feature pyramid rather than depending on a single level.
For \paper, longer rollouts increase L1 and reduce cosine at each level, so prediction drift affects both feature values and channel-vector alignment.
The advantage over SplatAD remains at 4.0\,s in all four levels.
These aligned feature measurements complement the planning results by locating differences at the observation interface; they do not assign equal downstream importance to every channel or spatial position.

\clearpage
\suppressfloats[t]
\setlength{\parskip}{4pt plus 1pt minus 1pt}
\titlespacing*{\paragraph}{0pt}{0pt}{.65em}
\section{Ablation visualizations}
\label{sec:supp-gallery-scenes}
\begin{figure}[!ht]
\centering
\includegraphics[width=0.75\textwidth]{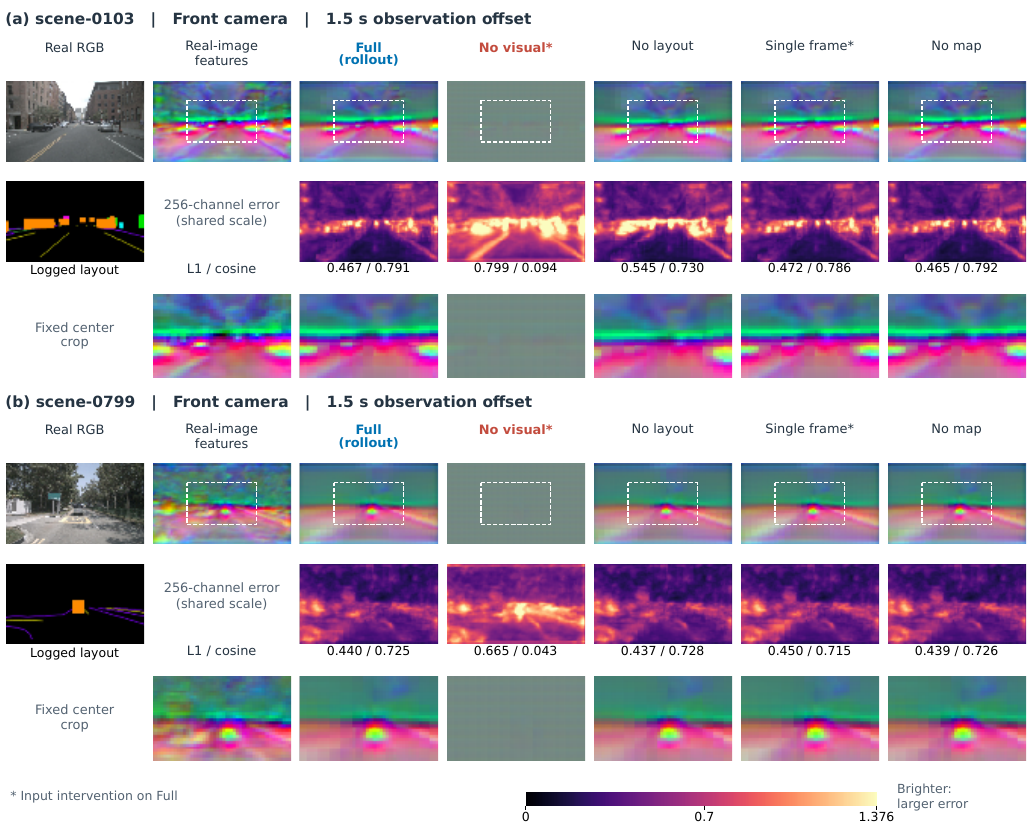}
\caption{\textbf{Removing visual input suppresses spatial feature structure.}
Two selected front-camera P4 rollouts at 1.5\,s show shared-PCA features, full-channel errors (brighter is larger, shared scale), and dashed-box crops, with RGB/layout context.
Labels give standardized L1 ($\downarrow$) and cosine ($\uparrow$); asterisks mark input interventions on Full.}
\label{fig:supp-gallery-scenes}
\end{figure}

\begin{figure}[!t]
\centering
\includegraphics[width=0.75\textwidth]{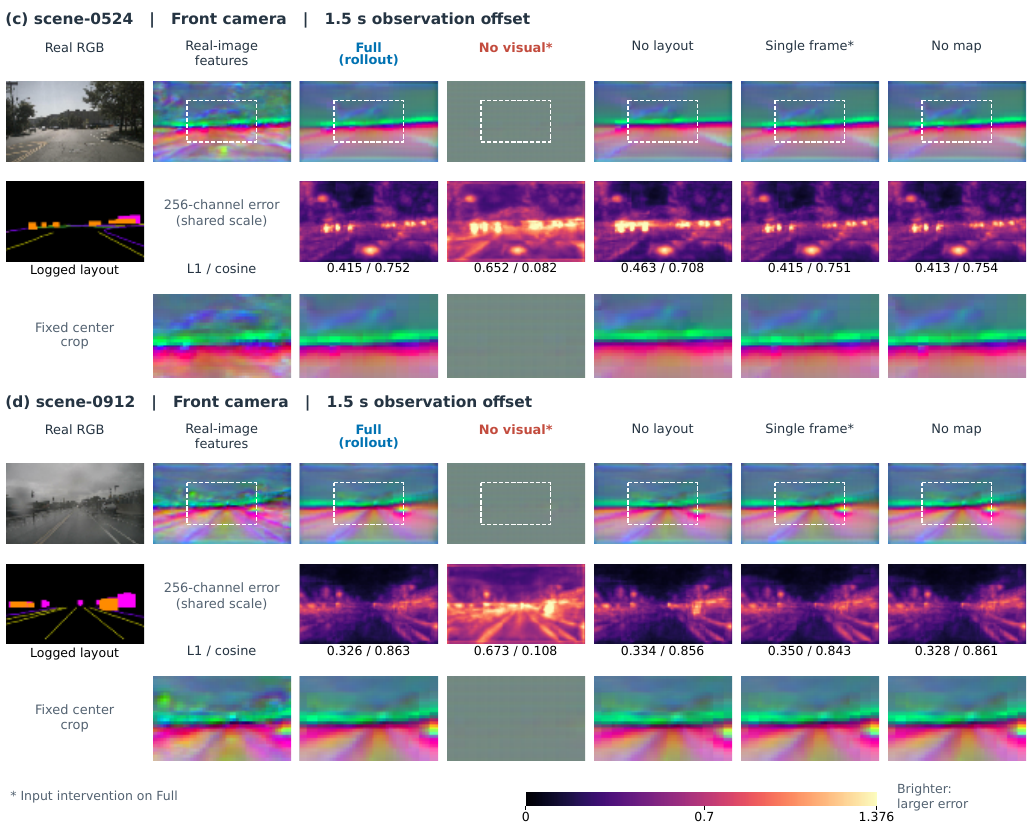}
\caption{\textbf{Two more scenes expose layout and context differences.}
(c) Localized No-layout errors at an intersection; (d) a larger Single-frame change on a rainy road.
Offset, PCA, error scale, crops, and asterisks follow \cref{fig:supp-gallery-scenes}.}
\label{fig:supp-gallery-additional}
\end{figure}

\noindent
The conditioning ablations in \cref{sec:analysis} measure changes in planning.
Here we inspect the spatial feature changes behind the corresponding input choices in four selected nuScenes scenes (\cref{fig:supp-gallery-scenes,fig:supp-gallery-additional}).
The diagnostic adds local evidence about visual history and layout, with full-channel scores alongside the projected feature views.

\paragraph{Rollout and comparison settings.}
All four cases start from four real feature frames at anchor index 8 and generate three observations to target index 11, a 1.5\,s offset.
Motion follows the log, and no future real features refresh the history.
No visual zeros Full's standardized FPN inputs at every step; zero corresponds to the training-channel mean before standardization.
Single frame retains only the latest feature frame and shortens the action/layout windows to one at every step.
These two settings intervene on Full at inference time.
No map and No layout use separately trained predictors that omit map conditioning and all layout conditioning, respectively.

\paragraph{Display and scoring.}
All views use one PCA fitted to real P4 features from the six-scene diagnostic batch, with fixed 1st/99th-percentile color limits.
The accompanying errors use all 256 channels and all $58\times100$ front-camera P4 positions after fixed training-statistic standardization.
L1 averages absolute differences; cosine averages per-position channel-vector similarity.
Scores describe each full view, whereas the fixed crop exposes local structure.
PCA colors identify feature variation, not object classes or detections.

\paragraph{Visual history supplies spatial detail.}
In \cref{fig:supp-gallery-scenes}, No visual produces nearly uniform PCA maps in both cases, while the full-channel errors increase along the road and vehicle regions.
Its L1 rises from Full's 0.467 to 0.799 in (a), and from 0.440 to 0.665 in (b).
Cosine falls to 0.094 and 0.043, respectively.
The joint change in appearance, L1, and cosine shows that the loss of spatial structure is not merely a PCA display effect.
Motion and layouts remain available, but they do not recover the observed feature detail under this intervention.
This supports the role of visual history in \cref{sec:interface}, while the planning consequence is measured separately in \cref{sec:analysis}.

\paragraph{One recent frame retains much of the visible structure.}
Single frame preserves the broad road arrangement and the structure at the central vehicle in (b).
Its L1 increases to 0.472 and 0.450, with lower cosine than Full in both cases.
The smaller changes than under No visual suggest that the latest feature frame carries much of the structure visible here, while a longer context improves its prediction.
Because the condition windows also shrink, this comparison concerns the complete context available to the predictor.

\paragraph{Layout differences depend on the selected scene.}
In (a), No layout weakens the crop's vehicle-associated structure and raises L1 to 0.545.
In (b), it retains the central structure and has slightly lower L1 than Full, 0.437 versus 0.440.
Visual history can therefore preserve a recognizable local structure in this example without layout conditioning.

\paragraph{Local feature similarity and planning measure different effects.}
No map stays close to Full in both the PCA views and full-channel scores.
This observation concerns one camera, one feature level, and two targets.
The planning ablation in \cref{sec:analysis} consumes all cameras and levels through fusion, temporal memory, and task heads.
A small spatially averaged feature difference can coexist with a change in a task-relevant region or downstream response.
The diagnostic thus complements that ablation by showing where feature changes are visible; the benchmark planning results remain the evidence for their effect on plans.

\paragraph{Layout differences concentrate near the vehicles.}
At the intersection in \cref{fig:supp-gallery-additional}(c), No layout has a brighter error band around the vehicle locations, although its PCA view retains the broad road structure.
L1 increases from 0.415 to 0.463.
The full-channel errors expose local discrepancies that are less apparent in the three-component projection.

\paragraph{Longer context helps on the rainy road.}
In \cref{fig:supp-gallery-additional}(d), Single frame increases errors across the road and right-side vehicle regions, raising L1 from 0.326 to 0.350.
The crop also shows a change in the structure around the road center.
Compared with the smaller Single-frame changes in (a)--(c), this case makes the contribution of the full temporal context more visible.

\end{document}